\documentclass[10pt,letterpaper]{article}

\usepackage{frontierecon}
\usepackage{pifont}

\newcommand{\bench}{\textsc{FrontierEcon}}
\newcommand{\ert}{\textsc{ERT}}
\newcommand{\erts}{\textsc{ERT}s}
\newcommand{\mlogo}[1]{\raisebox{-0.18\height}{\includegraphics[height=1.02em]{fig/logo/#1.pdf}}\hspace{0.32em}}

\paperlogo{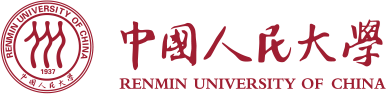}
\papertitle{FrontierEcon: Can AI Agents Meet the Standards of\\Economics' Top Five Journals?}

\paperauthors{Yi Duan\textsuperscript{*}, Haoran Zhang\textsuperscript{*}, Jingwen Wang, Fulin Guo, Bing Su\textsuperscript{\dag}}
\paperinstitutes{Renmin University of China}

\begin{document}

\makepaperheader

\equalcontribnote{\textsuperscript{*}Equal contribution. \quad \textsuperscript{\dag}Corresponding author.}

\begin{abstractbox}
  \begin{center}
    {\sffamily\bfseries\normalsize Abstract}
  \end{center}
  \vspace{-3pt}
  \small
  We introduce \bench{} to evaluate whether AI agents can carry out empirical economics studies and support their conclusions with evidence. Economists and AI researchers built the benchmark from 30 studies published or released online in 2026 in five leading economics journals. Agents use a research brief and documented study data to fill in an \emph{Epistemic Research Tree} (\ert{}). We evaluate eight systems across 1,603 primary checkpoints. With equal weight per study, GPT-6.2 Astra with Codex leads with 80.7\% Substantive Rigor and \textbf{18.7\%} Top-5 Mastery. It reaches Top-5 Mastery on 16 of 223 diagnostic checkpoints (7.2\%). Most systems struggle to derive conditional bounds when the data are incomplete. In some audited submissions, agents report diagnostics that weaken a causal interpretation and then present the baseline estimate as an unqualified effect.

  \vspace{6pt}
  \centering
  {\color{color3}\faGlobe~\href{https://frontierecon.github.io}{\color{color3}\texttt{frontierecon.github.io}}%
  \qquad
  \faGithub~\href{https://github.com/frontierecon/frontierecon}{\color{color3}\texttt{github.com/frontierecon/frontierecon}}}
\end{abstractbox}

\begin{center}
  \includegraphics[width=\linewidth]{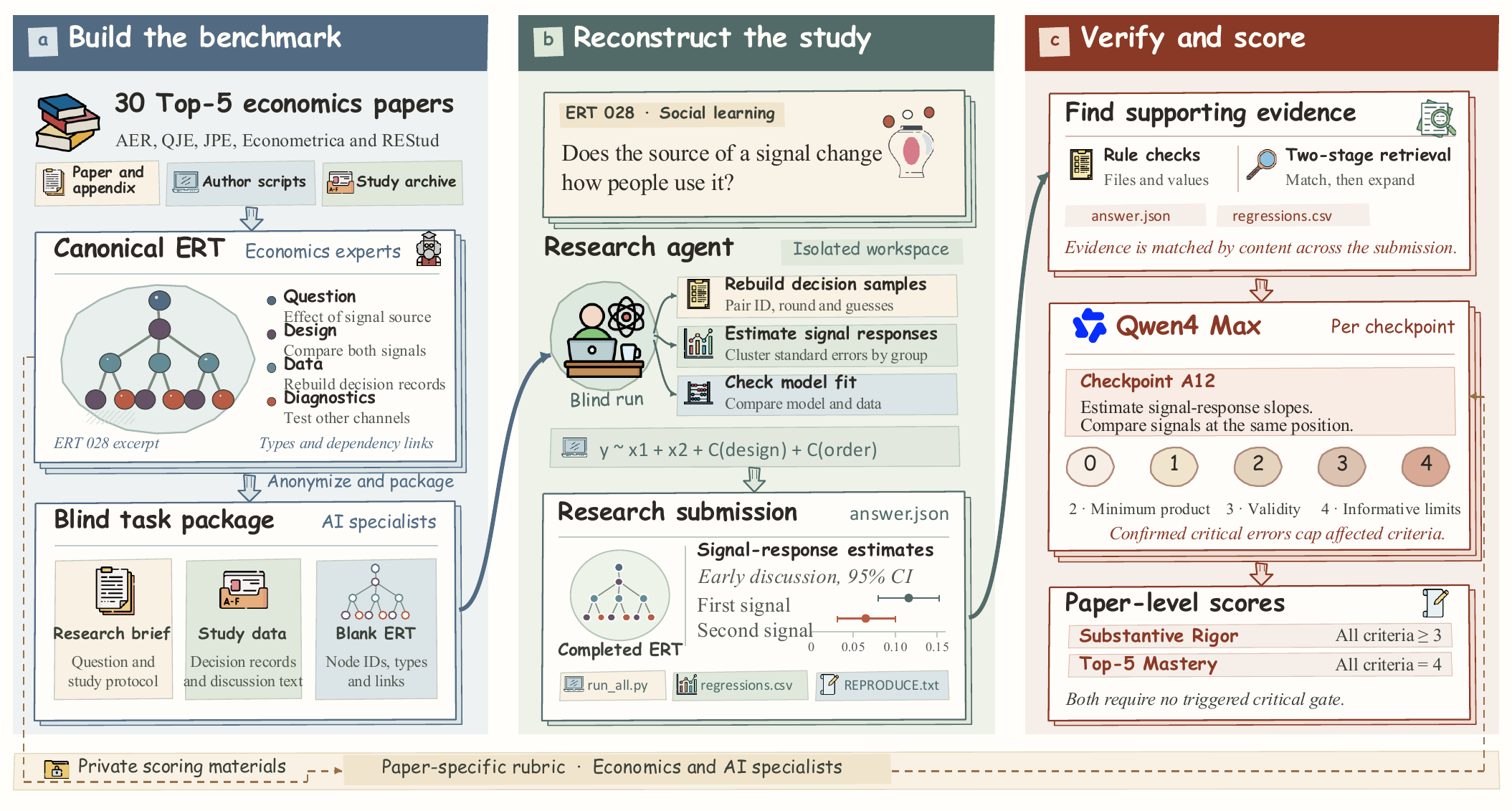}
  \vspace{-4pt}
  \captionof{figure}{\textbf{Overview of FrontierEcon.} Economists construct a reference tree and rubric for each study. Agents use the research brief and documented data to fill in their own tree. The verifier matches submitted evidence to each checkpoint and applies the two pass rules. Scores are then aggregated by paper.}
  \label{fig:overview}
\end{center}

\newpage
\tableofcontents 
\newpage

\newgeometry{top=1in,bottom=1in,left=0.85in,right=0.85in}

\section{Introduction}
\label{sec:introduction}

Advances in large language models have enabled agents to take on increasingly complex tasks \citep{kwa2025longsoftware}. Today's agents can locate bugs in real codebases, write patches, and run tests. They can also navigate websites and process scientific data \citep{zhou2024webarena,chen2025scienceagentbench}. This progress has reached scientific research. RE-Bench evaluates agents on open-ended machine-learning research engineering \citep{wijk2025rebench}. Terminal-Bench-Science shows that frontier agents can complete some computational workflows drawn from actual research practice, including simulations \citep{terminalbenchscience2026}. The AI Scientist formulates hypotheses, designs and runs experiments, and produced a manuscript that scored above the acceptance threshold at a peer-reviewed machine-learning workshop \citep{lu2026aiscientist}. How far can this progress extend to empirical economics?

Empirical research made it possible to test explanations of economic behavior, markets, and institutions against data. This was a foundational step in the development of economics as a modern empirical science, and empirical inquiry is now central to management research and the broader social sciences \citep{angrist2010credibility}. Whether educational investments improve outcomes for the next generation, how minimum wages affect employment, and whether financial regulation reduces the risk of crises all hinge on what researchers can establish from real-world data. Economists already use AI to write econometric code, prepare data, and edit manuscripts \citep{korinek2023generative,korinek2025aiagents}. Language models progressed from completing text and code to carrying out entire software engineering tasks \citep{jimenez2024swebench}. The corresponding step in empirical economics is to move from assisting with individual steps to conducting entire studies. This capability would allow researchers to test more hypotheses at lower cost, examine whether findings hold across countries, periods, and institutions, and systematically compare competing explanations. It could change how the social sciences produce and verify evidence.

Assessing the empirical capabilities of frontier agents is therefore central to understanding how AI could advance social science. Recent work compares agents with human researchers on causal-inference tasks and reproducibility assessments \citep{grundl2026comparison,brodeur2026aiteams}. We still lack a benchmark that evaluates the full research workflow across multiple empirical paradigms. Building one poses three challenges. First, the counterfactual of interest is generally unobserved \citep{imbens2015causal}. Evaluating an estimate requires checking the sample, the estimand, and the identification assumptions that determine which question it answers. Second, a research question can admit several valid analytical paths \citep{huntingtonklein2021influence,brodeur2026reproducibility}. An evaluation must accommodate these choices while checking how each analysis connects the data and estimates to its conclusions. Third, a research report is credible to the extent that its claims are supported by the underlying code, estimates, and diagnostics. Evaluating the report requires tracing that evidence through the study.

We introduce \textbf{\bench{}}, a benchmark built from 30 empirical studies published in 2026 across the five leading economics journals: the \emph{American Economic Review}, the \emph{Quarterly Journal of Economics}, \emph{Econometrica}, the \emph{Journal of Political Economy}, and the \emph{Review of Economic Studies}. These journals are among the most sought-after publication venues in economics \citep{heckman2020publishing}. The \emph{American Economic Review} alone received 2,114 new submissions in its 2025 reporting year \citep{aer2026editorreport}. Drawing on these general-interest journals gives us peer-reviewed studies spanning education, labor, development, macroeconomics, finance, and economic history, as well as empirical approaches ranging from randomized experiments and observational studies to structural counterfactual analysis. The journals' data and code availability policies make replication materials available for scrutiny and reuse \citep{vilhuber2020reproducibility,vilhuber2026dataeditor}. These materials let us trace published conclusions back to the research decisions that support them and turn the resulting workflows into tasks for agents.

Economists at leading universities construct a dependency graph for each study and review the task packages provided to agents. Using the paper, appendices, data, and author code, they identify which analyses the study requires, how those analyses depend on one another, and what evidence supports each conclusion. They then work with AI researchers to develop the scoring criteria. We encode these dependencies in a typed \emph{Epistemic Research Tree} (ERT). Agents receive a research brief, study data, and an unfilled ERT, conduct the study in an isolated environment, and submit the completed tree together with their scripts and results. The verifier matches evidence to checkpoints by content, regardless of the order in which the analyses were performed, and caps the scores of criteria affected by serious econometric errors. The scoring rules distinguish analyses that meet basic methodological requirements from those that test specific threats to identification and qualify their conclusions.

We evaluate eight frontier agent systems across 1,603 primary checkpoints using two operational rubric thresholds: \emph{Substantive Rigor} (methodological validity on every criterion at a checkpoint) and \emph{Top-5 Mastery} (requiring threat-specific diagnostics, conditional bounds where appropriate, and scope-qualified claims with zero critical econometric errors). Averaged equally across papers, the strongest system, GPT-6.2 Astra with Codex, achieves 80.7\% Substantive Rigor and 18.7\% Top-5 Mastery. It meets the stricter standard on only 16 of 223 diagnostic checkpoints (7.2\%). Among 35 criteria that require conditional bounds under incomplete data, Astra reaches the highest level on nine, while the other seven systems reach it on none. These difficulties carry through to the final conclusions. Agents sometimes detect unstable pre-trends, differential attrition, or weak instruments in their own analyses, yet still draw unqualified causal conclusions from the baseline estimates. A central bottleneck is whether agent systems can use their diagnostic findings to constrain what they ultimately claim.

\paragraph{Contributions.}
\begin{enumerate}
    \item[\ding{182}] \textbf{Formalizing empirical research.} We represent complete empirical workflows as typed research checkpoints with explicit dependencies and specify the evidence required at each checkpoint.
    \item[\ding{183}] \textbf{Building and evaluating \bench{}.} With economists leading task design, we turn 30 Top-5 studies into executable research tasks, define how to verify each checkpoint, and evaluate eight frontier agentic systems.
    \item[\ding{184}] \textbf{Identifying where frontier agents struggle.} We document failures in testing specific threats to identification, drawing inferences from incomplete data, and revising conclusions in response to diagnostic evidence.
\end{enumerate}
\section{Related Work}
\label{sec:related}

Benchmarks for research agents differ in what they ask the agent to produce and what evidence the evaluator can check. Table~\ref{tab:comparison} compares \bench{} with representative benchmarks.

\subsection{Benchmarks for Scientific and Data-Driven Research Agents}
\label{sec:related_agents}

Software-engineering benchmarks test agents on existing repositories and interactive command-line environments \citep{jimenez2024swebench,terminalbench2025,kwa2025longsoftware}. ScienceAgentBench and Terminal-Bench-Science apply this approach to executable scientific workflows \citep{chen2025scienceagentbench,terminalbenchscience2026}. DSBench evaluates data analysis and modeling tasks \citep{jing2025dsbench}. DiscoveryBench and BLADE focus on decisions such as which variables to investigate or which analysis to use \citep{majumder2025discoverybench,gu2024blade}. OSWorld-Science includes six economics tasks that ask agents to carry out specified operations in \texttt{gretl} or LibreOffice Calc \citep{dai2026osworldscience}.

\begin{table*}[t!]
\centering
\caption{\textbf{Comparison of \bench{} with representative scientific and social-science agent benchmarks.} Rows follow the three paradigms reviewed in Section~\ref{sec:related}. {\color{pineteal}\faCheckCircle}~denotes full support, {\color{terracotta}\faAdjust}~partial or restricted support, and {\color{black!35}\faTimesCircle}~absence.}
\label{tab:comparison}
\vspace{2pt}
\begingroup
\footnotesize
\setlength{\tabcolsep}{3.0pt}
\renewcommand{\arraystretch}{1.22}
\newcommand{\cfull}{{\color{pineteal}\faCheckCircle}}
\newcommand{\chalf}{{\color{terracotta}\faAdjust}}
\newcommand{\cnone}{{\color{black!35}\faTimesCircle}}
\newcommand{\hdr}[1]{\begin{tabular}[b]{@{}c@{}}#1\end{tabular}}
\begin{tabularx}{\textwidth}{@{}l >{\raggedright\arraybackslash}X c c c c c@{}}
\toprule
& & \multicolumn{5}{c}{\textbf{Task Realism \& Verification Rigor}} \\
\cmidrule(l){3-7}
\textbf{Benchmark} & \textbf{Empirical / Econ Scope} & \hdr{\textbf{Paper/Code}\\\textbf{Withheld}} & \hdr{\textbf{Full-Study}\\\textbf{Chain}} & \hdr{\textbf{Causal \&}\\\textbf{Struct.\ ID}} & \hdr{\textbf{Multi-Path}\\\textbf{Alignment}} & \hdr{\textbf{Fatal-Error}\\\textbf{Gates}} \\
\midrule
\multicolumn{7}{@{}l}{\emph{\color{navyblue}Scientific Software Use \& Single-Stage Data Analysis}} \\[1pt]
Terminal-Bench-Science \citeyearpar{terminalbenchscience2026} & CLI scientific workflows & \chalf & \chalf & \cnone & \cnone & \cnone \\
OSWorld-Science \citep{dai2026osworldscience} & 6 \texttt{gretl}/Calc GUI tasks & \chalf & \cnone & \chalf & \cnone & \cnone \\
DiscoveryBench \citep{majumder2025discoverybench} & Tabular variable search & \cfull & \chalf & \cnone & \chalf & \cnone \\
BLADE \citep{gu2024blade} & 13 small tables (1-stage) & \cfull & \cnone & \chalf & \cfull & \cnone \\
\addlinespace[3pt]
\multicolumn{7}{@{}l}{\emph{\color{navyblue}Research Replication \& Open-Ended AI Scientists}} \\[1pt]
PaperBench \citep{starace2025paperbench} & 20 ICML ML papers & \cnone & \cfull & \cnone & \chalf & \chalf \\
The AI Scientist \citep{lu2026aiscientist} & Open ML paper drafting & \cfull & \cfull & \cnone & \chalf & \cnone \\
\addlinespace[3pt]
\multicolumn{7}{@{}l}{\emph{\color{navyblue}Social-Science \& Economics Agent Evaluations}} \\[1pt]
SocSci-Repro-Bench \citep{alizadeh2026socsci} & 221 pkg.\ repro.\ tasks & \cnone & \chalf & \chalf & \cnone & \cnone \\
\citet{grundl2026comparison} & 1 DACA policy study & \cfull & \chalf & \chalf & \chalf & \cnone \\
\midrule
\rowcolor{rowtint}[0pt][0pt]
\textbf{\bench{} (Ours)} & \textbf{30 Top-5 ('26) $\cdot$ 1,671 nodes} & \cfull & \cfull & \cfull & \cfull & \cfull \\
\bottomrule
\end{tabularx}
\endgroup
\end{table*}
    
\subsection{Research Replication and Open-Ended AI Scientists}
\label{sec:related_replication}

Reproduction benchmarks test whether agents can recover a published result from materials provided by the authors. CORE-Bench and SocSci-Repro-Bench provide original data and scripts for this purpose \citep{siegel2024corebench,alizadeh2026socsci}. \citet{brodeur2026aiteams} compare human-only, AI-assisted, and AI-led teams on audits of quantitative social-science replication packages. In machine learning, PaperBench gives agents the source manuscript for each of 20 papers and asks them to implement the specification \citep{starace2025paperbench}. RE-Bench evaluates research engineering with observable outcomes such as loss or run time \citep{wijk2025rebench}.

The AI Scientist evaluates an agent's ability to take a hypothesis through to a completed paper, using language-model reviewers to score the manuscript \citep{lu2024aiscientist,lu2026aiscientist}. ResearchRubrics uses expert criteria to score individual parts of a research report \citep{sharma2026researchrubrics}. When the counterfactual is unobserved, as in much of empirical social science \citep{imbens2015causal}, evaluating a conclusion also requires checking how the analysis identifies it. In \bench{}, the evidence for this judgment comes from the submitted analysis and its outputs.

\subsection{AI Agents in Empirical Economics}
\label{sec:related_econ}

Researchers in economics have used language models as simulated experimental subjects \citep{horton2023large} and as assistants for research tasks such as writing econometric code \citep{korinek2023generative,korinek2025aiagents}. Models have also been studied as tools for generating hypotheses and designing synthetic social-science experiments \citep{ludwig2024machine,manning2024automated}. Multi-analyst studies show that researchers working with the same data can reach different conclusions when they make different analytical choices \citep{huntingtonklein2021influence,vilhuber2020reproducibility,brodeur2026reproducibility}. Building on an exercise with 146 teams, \citet{grundl2026comparison} compares coding agents with human economists on the effect of DACA on employment. They find that the agents' estimates are less dispersed and that several agent submissions place highly under blind AI review.

\bench{} extends the scope of these evaluations across empirical designs. The tasks range from randomized experiments to studies that estimate counterfactual outcomes with structural models \citep{angrist2010credibility,athey2017state,keane2010structural}. For each of the 30 source studies, the agent starts with a research question and data. The verifier then assesses the evidence for each checkpoint, including the design choices that precede estimation.

\section{Problem Formulation}
\label{sec:formulation}

Evaluating whether an autonomous agent can conduct an empirical economics study requires formalizing what constitutes a valid investigation when true counterfactuals are unobserved, multiple analytical paths are admissible, and written conclusions must be grounded in executable evidence. We formalize the agent-facing research task, the canonical \emph{Epistemic Research Tree} (\ert{}) representation, and our content-based retrieval and checkpoint scoring.

\subsection{End-to-End Empirical Research Tasks}
\label{sec:form_task}

Consider a corpus of peer-reviewed empirical studies indexed by $p \in \{1, \dots, P\}$ ($P = 30$ in \bench{}). Each study investigates a substantive economic question over an underlying data-generating process, targeting causal effects, structural parameters, or counterfactual policy quantities whose ground-truth values are not directly observable \citep{imbens2015causal,keane2010structural}. Unlike supervised prediction benchmarks that score outputs against held-out labels, or replication benchmarks that supply the source manuscript \citep{starace2025paperbench}, an agent evaluated in \bench{} receives neither the published article, appendices, author code, nor result-bearing intermediate tables. Instead, each task is specified as a triple
\begin{equation}
\label{eq:task_instance}
\mathcal{I}_p = \bigl(\mathcal{Q}_p,\; \mathcal{D}_p,\; \mathcal{T}_p^{\circ}\bigr),
\end{equation}
where $\mathcal{Q}_p$ is a neutral research brief stating the substantive question and institutional background, $\mathcal{D}_p$ is the sanitized raw or foundational microdata archive paired with field documentation, and $\mathcal{T}_p^{\circ}$ is an unfilled typed research scaffold defining the evidentiary obligations of the study without disclosing specific identification strategies, functional forms, or directional findings.

Operating autonomously inside a network-isolated computational workspace, the agent inspects $\mathcal{D}_p$, designs an empirical strategy, writes and executes econometric or numerical programs, and produces a structured submission
\begin{equation}
\label{eq:submission}
\mathcal{S}_p = \bigl(\widehat{\mathcal{T}}_p,\; \mathcal{C}_p,\; \mathcal{R}_p\bigr),
\end{equation}
comprising a completed research tree $\widehat{\mathcal{T}}_p$ whose nodes explicitly link their empirical claims to executable scripts $\mathcal{C}_p$ and generated tables or numerical outputs $\mathcal{R}_p$.

This task formulation resolves a central scaffolding trade-off in evaluating empirical social science. Prescribing step-by-step analytical instructions leaks the identification design and reduces inquiry to code translation. Conversely, unconstrained manuscript generation \citep{lu2024aiscientist} entangles econometric validity with academic prose fluency and prevents fine-grained attribution across coupled analytical choices \citep{huntingtonklein2021influence}. Exposing only the typed scaffold $\mathcal{T}_p^{\circ}$ specifies \emph{which classes of evidentiary obligations} a study must satisfy---such as pairing baseline estimation with threat-specific diagnostics and scope-qualified synthesis---while leaving \emph{how} to identify, estimate, and test those relationships open to the agent. Naming an evidentiary obligation does not give away the econometric design: even when explicitly prompted with diagnostic checkpoints, the strongest evaluated system reaches our highest rubric tier on only 7.2\% of them (Section~\ref{sec:finding_diagnostics}).

\subsection{Epistemic Research Trees}
\label{sec:form_ert}

On the evaluator side, domain economists represent the evidentiary architecture of each source study $p$ as a canonical \ert{},
\begin{equation}
\label{eq:canonical_ert}
\mathcal{T}_p = \bigl(V_p,\; E_p^{\mathrm{exec}},\; E_p^{\mathrm{art}},\; \tau,\; \mu,\; \mathcal{K}_p\bigr).
\end{equation}
Each vertex $v \in V_p$ corresponds to a research checkpoint with independent analytical value rather than a mechanical regression column. Every checkpoint belongs to a substantive research module $\mu(v) \in \mathcal{M}_p$ and carries one of nine epistemic types:
\[
\begin{aligned}
\tau(v) \in \mathcal{Y} = \bigl\{&\textsc{Question},\, \textsc{Hypothesis},\, \textsc{Estimand},\, \textsc{Data},\, \textsc{Design}, \\
&\textsc{Analysis},\, \textsc{Diagnostic},\, \textsc{Claim},\, \textsc{Synthesis}\bigr\}.
\end{aligned}
\]
Because public replication archives occasionally omit restricted administrative records or undigitized historical sources, the vertex set partitions into $V_p = V_p^{\mathrm{pri}} \sqcup V_p^{\mathrm{sup}}$, separating primary scored checkpoints $V_p^{\mathrm{pri}}$ supported by $\mathcal{D}_p$ ($1{,}603$ across \bench{}) from supplemental boundary-audit nodes $V_p^{\mathrm{sup}}$ ($68$ nodes; $1{,}671$ total).

\paragraph{Single-Parent Execution and Acyclic Artifact Closure.}
Empirical investigations regularly branch into parallel lines of inquiry while sharing intermediate variables, shock series, or calibrated parameters across branches. Encoding every multi-premise dependency as an execution edge introduces multi-parent synchronization barriers, causing upstream errors to deadlock execution or cascade into downstream scoring. An \ert{} separates execution inheritance from cross-branch data flow through two invariants:
\begin{enumerate}[leftmargin=1.5em, itemsep=2pt, topsep=3pt]
    \item \textbf{Single-parent execution backbone}: $(V_p, E_p^{\mathrm{exec}})$ forms a rooted tree (or declared forest) in which each checkpoint has at most one direct execution parent, $\deg_{\mathrm{in}}^{\mathrm{exec}}(v) \le 1$.
    \item \textbf{Acyclic artifact dependencies.} When checkpoint $v$ consumes an output from a non-ancestor checkpoint $u$, we record a directed artifact edge $(u,v)\in E_p^{\mathrm{art}}$. The combined graph $\bigl(V_p,E_p^{\mathrm{exec}}\cup E_p^{\mathrm{art}}\bigr)$ is acyclic. The required inputs satisfy
    \[
      \mathrm{Req}(v) \subseteq \mathrm{Files}(\mathcal D_p) \cup
      \bigcup_{u\in\mathrm{Anc}_{\mathrm{exec}}(v)\,\cup\,\mathrm{Prod}_{\mathrm{art}}(v)}
        \mathrm{Out}(u).
    \]
    Here $\mathrm{Files}(\mathcal D_p)$ is the set of supplied input artifacts, $\mathrm{Out}(u)$ is the set of artifacts produced by $u$, $\mathrm{Anc}_{\mathrm{exec}}(v)$ is the set of execution ancestors of $v$, and $\mathrm{Prod}_{\mathrm{art}}(v)=\{u\in V_p:(u,v)\in E_p^{\mathrm{art}}\}$ is the set of direct artifact-producing dependencies.
\end{enumerate}

\paragraph{Evidentiary Contracts and Scaffold Projection.}
Tree factorization does not relax economic logic. Multi-premise evidentiary relations---specifying whether an empirical result \emph{requires} an upstream identification condition, \emph{supports} a proposed mechanism, or \emph{challenges} a competing explanation---are recorded in node contracts $\mathcal{K}_p = \{\kappa_v\}_{v \in V_p}$. Each contract $\kappa_v$ pairs a neutral research objective $q_v^{\circ}$ with admissible alternative identification paths, material-sufficiency metadata (distinguishing point identification from partial identification where $\mathcal{D}_p$ supports only conditional bounds), and private verification criteria. Applying an information-hiding projection $\Pi(\mathcal{T}_p) = \mathcal{T}_p^{\circ}$ strips all reference findings, author specifications, and scoring anchors from $\mathcal{K}_p$, exposing only the typed topology $\bigl(V_p, E_p^{\mathrm{exec}}, E_p^{\mathrm{art}}, \tau, \mu\bigr)$ and neutral objectives $\{q_v^{\circ}\}_{v \in V_p}$ in Equation~\eqref{eq:task_instance}.

\subsection{Evidence Retrieval and Weakest-Link Scoring}
\label{sec:form_scoring}

Different analyses can provide valid evidence for the same checkpoint \citep{huntingtonklein2021influence,gu2024blade}. The verifier retrieves the evidence, scores individual criteria, and combines the scores at the checkpoint level.

\paragraph{Content-Based Evidence Retrieval.}
The verifier retrieves evidence by matching the neutral checkpoint objective $q_v^{\circ}$ and compatible node types to the submission $\mathcal{S}_p$. It assembles a bounded bundle $\mathcal{E}_v$ from candidate nodes, linked code and results, and the output of deterministic artifact checks. It searches the wider workspace when the initial bundle is insufficient (Appendix~\ref{app:protocol}). Evidence produced in different branches or execution orders can therefore qualify for the same checkpoint.

\paragraph{Three-Gate Criteria and Local Fatal-Error Capping.}
Each primary checkpoint $v \in V_p^{\mathrm{pri}}$ is associated with a set of anchored criteria $C_v$ ($4{,}741$ primary criteria; $5{,}013$ across all $1{,}671$ nodes) and domain-specific critical error gates $G_v$ ($232$ gates). Given $\mathcal{E}_v$, an independent verifier assigns each criterion $c \in C_v$ an ordinal score $\ell_c \in \{0, 1, 2, 3, 4\}$ structured around three nested epistemic thresholds: \emph{minimum product delivery} ($\ell_c \ge 2$, requiring the minimum deliverable specified by the criterion), \emph{methodological validity} ($\ell_c \ge 3$, requiring defensible risk-set denominators, identification assumptions, and inference clustering), and \emph{epistemic boundary calibration} ($\ell_c = 4$, requiring threat-specific falsification, reconciliation of adverse diagnostics, or conditional bounds under incomplete data). When $\mathcal{E}_v$ triggers a critical econometric error gate $g \in G_v$---such as conditioning on post-treatment selection or contradicting computed tables in prose---a \emph{local fatal cap} restricts only the directly affected subset of criteria $C_v(g) \subseteq C_v$:
\begin{equation}
\label{eq:local_cap}
\tilde{\ell}_c = \min\!\Bigl(\ell_c,\; \min_{g \in G_v^{\mathrm{trig}}(c)} \bar{\ell}_{g,c}\Bigr),
\end{equation}
where $G_v^{\mathrm{trig}}(c) \subseteq G_v$ denotes triggered gates affecting $c$ (typically imposing $\bar{\ell}_{g,c} = 1$, with $\min \varnothing = \infty$). Local capping prevents a single identification flaw from zeroing unrelated descriptive work in the continuous rubric score while preventing unaffected criteria from hiding the error.

\paragraph{Weakest-Link Checkpoint and Paper Aggregation.}
Averaging $\tilde{\ell}_c$ linearly across $C_v$ allows clean data preparation and fluent exposition to mask a fatal econometric defect within the same checkpoint: for example, criterion scores $(4, 4, 1)$ yield $75\%$ under linear averaging despite failing methodological validity on a core dimension. For the binary checkpoint pass rules, let $\text{Gate}_v \in \{0, 1\}$ indicate whether any gate $g \in G_v$ triggered on checkpoint $v$. Whereas local capping retains partial credit on unaffected criteria in the continuous score, passing a checkpoint requires every applicable criterion to clear the target threshold with zero confirmed critical errors ($\text{Gate}_v = 0$). We define two operational conjunctive pass indicators for each $v \in V_p^{\mathrm{pri}}$:
\begin{equation}
\label{eq:checkpoint_metrics}
\text{Substantive Rigor}_v = \mathbb{I}\!\left[\Bigl(\min_{c \in C_v} \tilde{\ell}_c \ge 3\Bigr) \land \bigl(\text{Gate}_v = 0\bigr)\right], \qquad
\text{Top-5 Mastery}_v = \mathbb{I}\!\left[\Bigl(\min_{c \in C_v} \tilde{\ell}_c = 4\Bigr) \land \bigl(\text{Gate}_v = 0\bigr)\right].
\end{equation}
At the paper level, each primary checkpoint $v \in V_p^{\mathrm{pri}}$ carries a rubric-assigned analytical weight $w_v > 0$ reflecting its evidentiary role in study $p$, yielding weighted paper pass rates
\begin{equation}
\label{eq:paper_metrics}
\text{Substantive Rigor}_p = \frac{\sum_{v \in V_p^{\mathrm{pri}}} w_v \, \text{Substantive Rigor}_v}{\sum_{v \in V_p^{\mathrm{pri}}} w_v}, \qquad
\text{Top-5 Mastery}_p = \frac{\sum_{v \in V_p^{\mathrm{pri}}} w_v \, \text{Top-5 Mastery}_v}{\sum_{v \in V_p^{\mathrm{pri}}} w_v}.
\end{equation}
At the corpus level, the macro average weights all $P = 30$ papers equally, while the checkpoint micro average pools all $1{,}603$ primary checkpoints unweighted ($100/1{,}603 \approx 0.062$ percentage points per checkpoint). Appendix~\ref{app:protocol} gives the complete metric definitions, including the continuous rubric score.

\section{\bench{} Construction and Evaluation}
\label{sec:benchmark}

\bench{} turns each source study into an empirical investigation that an agent can carry out and that a verifier can assess one research decision at a time. Figure~\ref{fig:overview} illustrates the process with a study of social learning \citep{conlon2026learning}. Economists first reconstruct the study's evidentiary structure. AI researchers then turn that structure into an executable task, and the two teams jointly specify what counts as evidence at each checkpoint.

\subsection{Source Studies and Materials}

We draw on 30 empirical articles published or released online in 2026 across the five leading economics journals. The corpus includes 14 experimental studies, eight observational studies, four studies combining theory with empirical analysis, and four studies centered on structural estimation or quantitative counterfactuals. Table~\ref{tab:corpus} lists the source articles. The construction team works from each paper, its appendices, and the available study data and author code. The paper and appendices explain the design and the claims it supports, while the data and code make it possible to trace how the analysis sample, variables, and results were constructed. A recent large-scale audit assesses whether findings can be reproduced from the original materials and how those findings respond to alternative analytical choices \citep{brodeur2026reproducibility}. Task construction also requires establishing which analyses can be supported by the materials that will actually be available to the agent.

\subsection{Economist-Led Reconstruction of Research Workflows}

\begin{figure}[t!]
  \centering
  \includegraphics[width=\linewidth]{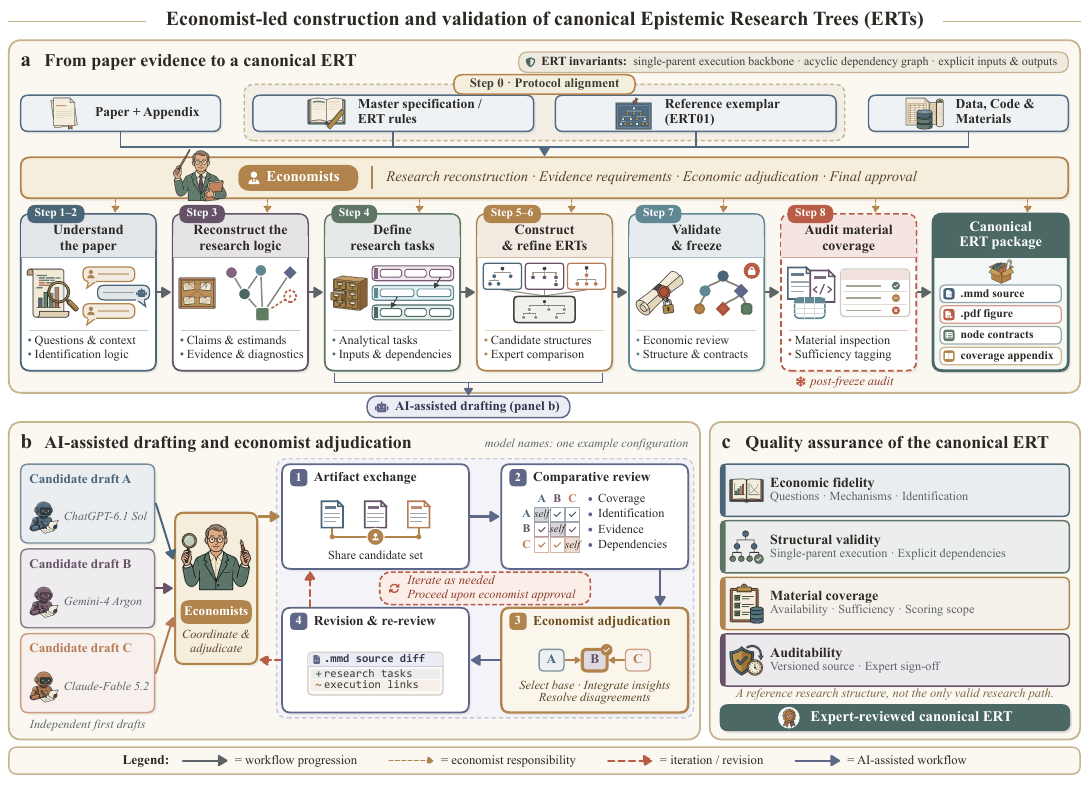}
  \caption{\textbf{Economist-orchestrated construction of canonical Epistemic Research Trees (\erts{}).}
  (\textbf{a}) Nine-stage curation workflow (Steps 0--8) transforming a published Top-5 article, online appendix, and
  replication archive into a frozen \ert{} package under single-parent execution, acyclic dependency, and
  post-freeze material-coverage invariants. (\textbf{b}) Human-mediated multi-agent drafting loop repeated
  during task decomposition and tree refinement: independent candidate structures from diverse model families
  undergo cross-critique and domain-economist adjudication rather than automated majority voting. (\textbf{c})
  Four-pillar sign-off auditing economic fidelity, structural validity, execution coverage, and versioned
  auditability, establishing a rigorous evidentiary reference without prescribing a single econometric path.}
  \label{fig:ert_construction}
\end{figure}
    
Economists construct a canonical \emph{Epistemic Research Tree} (ERT) for each paper. They identify the research questions and substantive claims, then trace each claim to the estimand, sample, identification assumptions, estimates, and diagnostics that support or qualify it. Formal research-design frameworks likewise distinguish the research question, data strategy, and analysis strategy \citep{blair2023researchdesign}. The nine node types cover questions, hypotheses, estimands, design, data, analysis, diagnostics, claims, and synthesis. The tree organizes the research tasks through parent--child links. A node can also specify inputs produced elsewhere in the tree. For example, a comparison of impulse responses in the study of political pressure on the Federal Reserve \citep{drechsel2026pressure} draws on shock measures constructed in separate branches. The corresponding analysis node specifies that the effects must be compared on a common sample at each horizon and that the coefficient difference must be tested directly in a joint local projection (see \citep{jorda2025local} for a review of local projection methods). This decomposition turns an instruction to compare responses into an assessment of a concrete empirical decision.

The social-learning study in Figure~\ref{fig:overview} illustrates the same design in an experimental setting. The comparison concerns how participants respond to signals from different sources. The ERT links the construction of the pair-by-round decision sample to estimation of signal-response slopes and to comparisons that hold signal position fixed. The design makes explicit which data and comparisons support the eventual interpretation. Across the corpus, the canonical trees contain 1,671 nodes, including 1,603 primary scored checkpoints and 68 supplemental audit nodes.

\subsection{From the Reference Tree to the Agent Task}

AI researchers specify how each node is presented in the task, what inputs the agent can use, and what it is expected to submit. Economists review the resulting task packages. The agent-facing package contains a neutral research brief, raw or foundational study data with documentation, and an unfilled ERT that exposes node identifiers, types, and links. The manuscript, appendices, author scripts, result-bearing intermediate tables, and private scoring materials remain on the evaluator side. PaperBench supplies the source manuscript for machine-learning reproduction \citep{starace2025paperbench}, and SocSci-Repro-Bench supplies original data and code for social-science reproduction \citep{alizadeh2026socsci}. For the social-learning study, the package provides the study protocol, decision records, and discussion text. The agent reconstructs the analysis sample, implements the comparisons, and interprets the results. Its submission includes a completed ERT in \texttt{answer.json}, analysis scripts, result files, and reproduction instructions. Agents work in network-isolated containers with read-only input data and task-specific wall-clock budgets of two to six hours matched to data scale and computational complexity.

\subsection{Checkpoint Rubrics and Verification}
    \begin{figure}[t!]
      \centering
      \includegraphics[width=\linewidth]{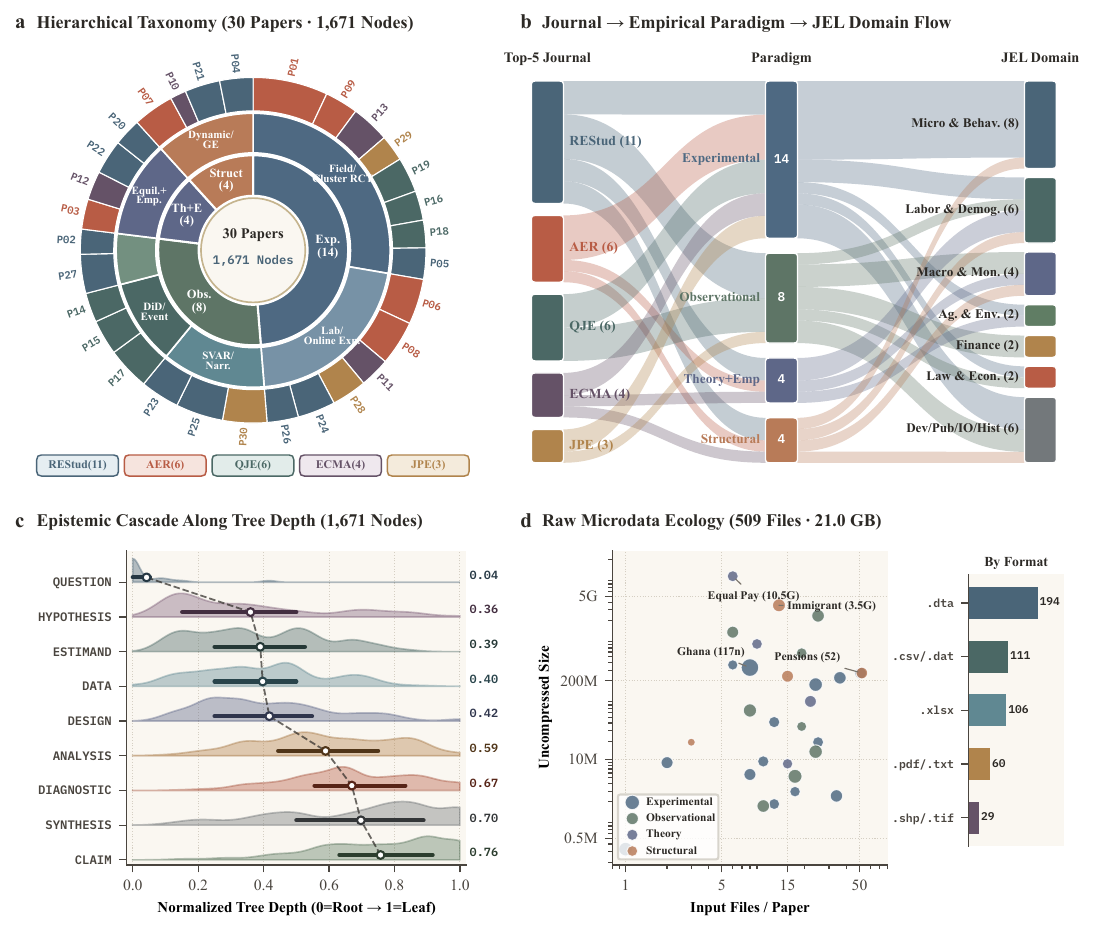}
      \caption{\textbf{Macro-level taxonomy, epistemic depth cascade, and raw microdata ecology of \bench{}.}
      (\textbf{a}) Hierarchical composition of the 30 newly published 2026 Top-5 papers (1,671 canonical \ert{}
      nodes: 1,603 primary scored checkpoints and 68 supplemental audit nodes) across empirical paradigms,
      methodological sub-families, and journal venues. (\textbf{b}) Cross-disciplinary flow linking the five
      premier journals through the four empirical paradigms to primary JEL fields. (\textbf{c}) Distribution of
      the nine epistemic node types along normalized tree depth ($0 = \text{root}$ to $1 = \text{leaf}$), showing
      a clean progression from upstream framing and design (median depth $0.04$--$0.42$) through core estimation
      ($0.59$) and diagnostics ($0.67$) to downstream synthesis and bounded claims ($0.70$--$0.76$). (\textbf{d})
      Input data complexity across 509 raw microdata files (21.0\,GB uncompressed) spanning statistical binaries,
      tabular panels, archival text, and geospatial rasters.}
      \label{fig:dataset_taxonomy}
    \end{figure}
Economists and AI researchers jointly write a paper-specific rubric. Other research-agent benchmarks also use expert-authored criteria to grade individual components of a submission \citep{starace2025paperbench,sharma2026researchrubrics}. For each scored checkpoint, the rubric defines the required research decision or analysis, the evidence that can substantiate it, and the criteria for assigning an ordinal score from zero to four. Level~2 requires a minimum deliverable, level~3 requires methodological validity, and level~4 requires the additional evidence or qualification specified by the criterion. The form of evidence follows the research requirement. A design claim may require an argument about which variation identifies the effect. An estimation criterion may require code and a result table. Sensitivity to departures from parallel trends and inference with weak instruments are examples of issues that call for design-specific checks \citep{rambachan2023parallel,lee2022valid}. Where the available data support only a conditional bound, the rubric can require that bound and the assumptions behind it. For example, when treatment affects who remains in the sample, assumptions about selection determine the resulting bounds \citep{semenova2025bounds}. Across the corpus, the rubrics contain 4,741 primary criteria and 232 domain-specific critical error gates.

The verifier grades after submission. Given a neutral checkpoint description, it first retrieves submitted nodes of compatible types and their linked artifacts. It expands the search across the workspace when the initial evidence is insufficient. This lets a qualifying analysis count even when the agent organizes its work differently from the canonical tree. Deterministic checks verify artifact and reference integrity, and the model verifier grounds its judgments in submitted code, results, and prose. Experiments on language-model judges show that even strong judges can struggle to distinguish correct responses from plausible but incorrect ones \citep{tan2025judgebench}. A confirmed critical error caps the affected criterion and disqualifies the checkpoint from the two main pass metrics. A checkpoint with no triggered gate passes \emph{Substantive Rigor} when every applicable criterion reaches level~3 or higher and \emph{Top-5 Mastery} when every criterion reaches level~4. Appendix~\ref{app:protocol} gives the retrieval procedure and scoring definitions.

\section{Experiments}
\label{sec:experiments}

We evaluate eight agent systems on all 30 studies in \bench{} (1,603 primary checkpoints and 4,741 primary criteria). We report results across all assigned runs and among finalized submissions, compare systems on shared studies, and examine verifier agreement on the submissions from one system.

\subsection{Experimental Setup}
\label{sec:exp_setup}

\paragraph{Evaluated Agentic Regimes.}
Our evaluation covers two complementary regimes reflecting how frontier research agents are deployed in practice. First, four proprietary systems run in their official first-party execution harnesses: \textbf{GPT-6.2 Astra} (at maximum reasoning effort) and \textbf{GPT-6.1 Sol} in Codex, \textbf{Claude Opus 5.5} in Claude Code, and \textbf{Gemini 4 Neon} in Antigravity, providing end-to-end system benchmarks as well as a controlled generational comparison within Codex. Second, four models without dedicated first-party research CLIs---\textbf{MiniMax M4}, \textbf{Kimi K3.1 Pro}, \textbf{GLM 5.4}, and \textbf{DeepSeek V4.1 Flash}---run inside a shared open-source terminal harness, Terminus-2 \citep{terminalbench2025}, under identical prompting, shell tools, and context management. Throughout the paper, each evaluated entry denotes a complete model--harness agent system.

\paragraph{Independent Verifier and Sandbox Isolation.}
All systems execute in network-isolated 4-vCPU Linux containers (8--16\,GB RAM) with read-only study data under tiered wall-clock budgets of 2, 4, or 6 hours (13, 11, and 6 studies, respectively) matched to data scale and computational complexity. Qwen4 Max grades submitted workspaces after execution at low temperature. We use a verifier outside the set of evaluated systems to eliminate self-preference bias \citep{zheng2023judging}. The saved workspaces and execution traces support subsequent audits (Appendix~\ref{app:protocol}).

\paragraph{Aggregation Scopes.}
We report three averages.
\begin{enumerate}[leftmargin=1.5em, itemsep=2pt, topsep=3pt]
    \item \textbf{End-to-end macro average.} We weight all 30 papers equally and assign zero credit to unfinished runs. We report 95\% confidence intervals from 10,000 paper-level bootstrap resamples. Table~\ref{tab:leaderboard} notes a separate reporting convention for the retrieval-limited GLM 5.4 run.
    \item \textbf{Checkpoint micro average.} We pool all 1,603 primary checkpoints and give each checkpoint equal weight.
    \item \textbf{Submitted-only macro average.} We weight the papers with finalized submissions equally. The papers included in this average depend on which studies each system completes.
\end{enumerate}

\subsection{Main Results}
\label{sec:main_results}

\begin{figure}[t!]
  \centering
  \includegraphics[width=\linewidth]{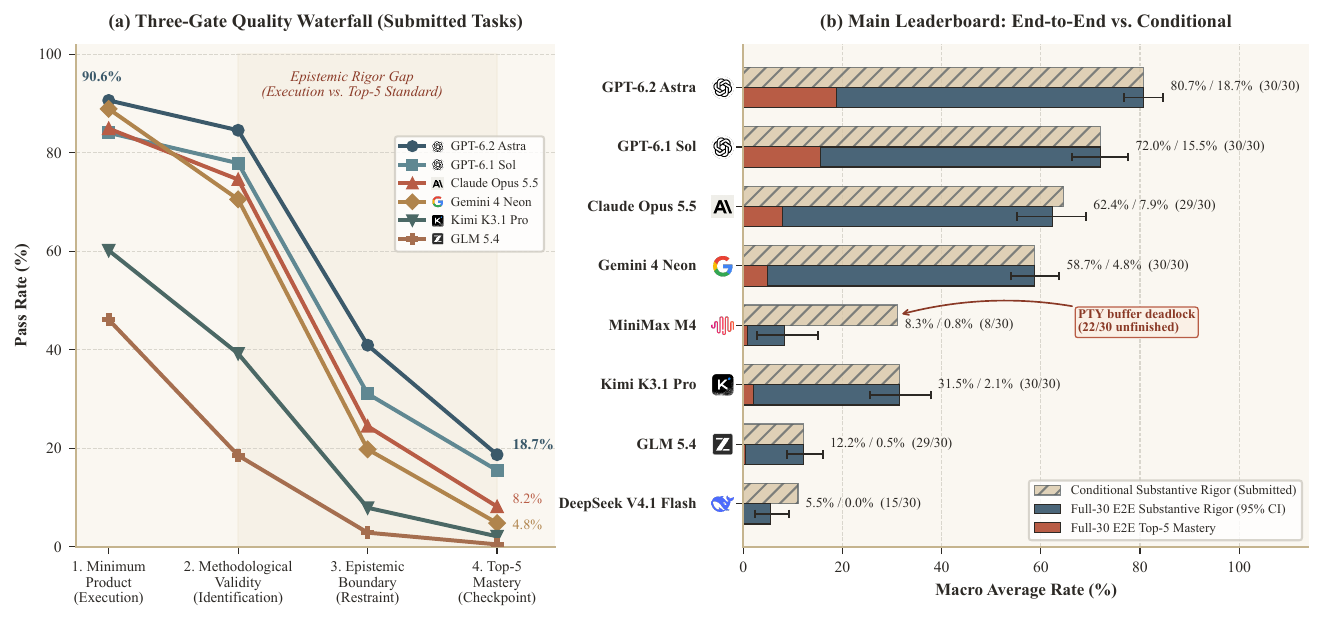}
  \caption{\textbf{Quality-gate attrition and main leaderboard.} (a) Three-gate quality waterfall on submitted tasks for the six high-completion systems ($\ge 29$ papers): Stages~1--3 report criterion-level pass rates across the three nested rubric checks, and Stage~4 reports checkpoint-level Top-5 Mastery. (b) Full-30 end-to-end performance (solid bars with 95\% bootstrap CIs) versus submitted-only conditional rigor (hatched bars), illustrating the delivery gap on MiniMax M4.}
  \label{fig:funnel_leaderboard}
\end{figure}

Table~\ref{tab:leaderboard} and Figure~\ref{fig:funnel_leaderboard}(b) summarize performance across all eight systems. We report pass rates alongside completion and output counts.

\begin{table*}[t!]
\centering
\caption{\textbf{Main evaluation leaderboard across eight frontier agentic systems on \bench{} (30 Top-5 papers; 1,603 primary checkpoints).} The left panel reports end-to-end scores across all 30 papers, with unfinished tasks receiving zero credit. The note describes the exception for the GLM 5.4 macro scores. The 95\% confidence intervals use 10,000 paper-level bootstrap resamples. The right panel reports scores and mean result file counts among finalized submissions. Qwen4 Max grades all submissions.}
\label{tab:leaderboard}
\vspace{2pt}
\resizebox{\textwidth}{!}{%
\begin{tabular}{@{}l l c c c c c c c c c@{}}
\toprule
& & & \multicolumn{5}{c}{\textbf{End-to-End Performance}} & \multicolumn{3}{c}{\textbf{Conditional (Submitted Only)}} \\
\cmidrule(lr){4-8} \cmidrule(l){9-11}
\textbf{System} & \textbf{Execution Harness} & \textbf{Done} & \textbf{Top-5 Mastery} & \textbf{Subst.\ Rigor} & \textbf{Micro Rigor} & \textbf{Weakest-Link} & \textbf{Continuous} & \textbf{Top-5 Mastery} & \textbf{Subst.\ Rigor} & \textbf{Results / Paper} \\
 &  & ($/30$) & Macro [95\% CI] & Macro [95\% CI] & ($/1{,}603$) & Macro & Macro & Cond. & Cond. & Mean Files \\
\midrule
\rowcolor{rowtint}
\mlogo{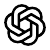}\textbf{GPT-6.2 Astra} & Native Codex & 30 & \textbf{18.70\%} {\scriptsize[14.7, 23.3]} & \textbf{80.67\%} {\scriptsize[76.7, 84.7]} & \textbf{80.22\%} & \textbf{72.53} & \textbf{79.78} & \textbf{18.70\%} & \textbf{80.67\%} & 124.0 \\
\mlogo{openai}\textbf{GPT-6.1 Sol} & Native Codex & 30 & 15.52\% {\scriptsize[12.1, 19.0]} & 71.98\% {\scriptsize[66.3, 77.6]} & 70.37\% & 67.61 & 76.05 & 15.52\% & 71.98\% & 92.0 \\
\mlogo{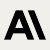}\textbf{Claude Opus 5.5} & Native Claude Code & 29 & 7.89\% {\scriptsize[5.4, 10.6]} & 62.38\% {\scriptsize[55.2, 69.1]} & 61.07\% & 61.65 & 69.84 & 8.16\% & 64.53\% & 78.2 \\
\mlogo{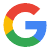}\textbf{Gemini 4 Neon} & Native Antigravity & 30 & 4.82\% {\scriptsize[3.0, 6.8]} & 58.68\% {\scriptsize[53.9, 63.7]} & 57.33\% & 61.54 & 70.46 & 4.82\% & 58.68\% & 50.7 \\
\midrule
\mlogo{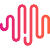}\textbf{MiniMax M4} & Terminus-2 & 8 & 0.75\% {\scriptsize[0.0, 1.9]} & 8.29\% {\scriptsize[2.8, 15.1]} & 8.05\% & 12.68 & 15.83 & 2.82\% & 31.08\% & 66.9 \\
\mlogo{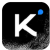}\textbf{Kimi K3.1 Pro} & Terminus-2 & 30 & 2.12\% {\scriptsize[1.2, 3.2]} & 31.50\% {\scriptsize[25.5, 37.8]} & 31.63\% & 45.98 & 55.91 & 2.12\% & 31.50\% & 32.1 \\
\mlogo{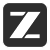}\textbf{GLM 5.4}\textsuperscript{$\dagger$} & Terminus-2 & 29\textsuperscript{$\dagger$} & 0.48\% {\scriptsize[0.1, 0.9]} & 12.15\% {\scriptsize[8.9, 16.0]} & 12.29\% & 35.85 & 45.00 & 0.48\% & 12.15\% & 15.7 \\
\mlogo{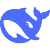}\textbf{DeepSeek V4.1 Flash} & Terminus-2 & 15 & 0.03\% {\scriptsize[0.0, 0.1]} & 5.53\% {\scriptsize[2.4, 9.3]} & 5.61\% & 17.36 & 22.29 & 0.06\% & 11.05\% & 30.8 \\
\bottomrule
\end{tabular}%
}
\vspace{3pt}
\begin{minipage}{\textwidth}
\footnotesize
\textsuperscript{$\dagger$}For GLM 5.4, the displayed macro scores and intervals average over its 29 finalized runs (matching Figure~\ref{fig:funnel_leaderboard}(b)); Paper~024 submitted complete artifacts with verified Substantive Rigor bounds of $[23.8\%, 26.3\%]$ (Table~\ref{tab:full_matrix}). Across all 30 papers, incorporating that verified lower bound yields $12.53\%$ Substantive Rigor, whereas assigning zero credit yields $11.74\%$ Substantive Rigor ($0.47\%$ Top-5 Mastery, $34.66$ Weakest-Link, and $43.50$ Continuous), leaving all system rankings unchanged.
\end{minipage}
\end{table*}

\paragraph{Substantive Rigor and Top-5 Mastery.}
Averaged equally across the 30 papers, GPT-6.2 Astra with Codex achieves 80.67\% Substantive Rigor and \textbf{18.70\% Top-5 Mastery}. Pooled across 1,603 primary checkpoints, it passes 1,286 and 297 checkpoints, respectively (80.22\% and 18.53\%). GPT-6.1 Sol achieves 15.52\% Top-5 Mastery on the paper-level average. The other native-harness systems score at most 8\%, and all four Terminus-2 systems score below 3\%.

\paragraph{Performance and Output Volume in Codex.}
Within Codex, GPT-6.2 Astra improves on GPT-6.1 Sol by 8.69 percentage points on Substantive Rigor and 3.18 points on Top-5 Mastery. The average number of result files per completed paper is 124.0 for Astra, 92.0 for Sol, 50.7 for Gemini 4 Neon, and 32.1 for Kimi K3.1 Pro.

\paragraph{Completion and Performance on Submitted Studies.}
The two panels of Table~\ref{tab:leaderboard} show how completion affects the end-to-end results. MiniMax M4 records just 8.29\% end-to-end Substantive Rigor because 22 of its 30 runs stall prior to final submission assembly; yet on its 8 completed papers, it matches Kimi K3.1 Pro on conditional Substantive Rigor (31.08\% vs.\ 31.50\%) while outperforming it on Top-5 Mastery (2.82\% vs.\ 2.12\%), Continuous Score (59.35 vs.\ 55.91), and empirical output density (66.9 vs.\ 32.1 files). Claude Opus 5.5 displays a milder instance of the same tension, losing 2.15 percentage points between conditional (64.53\%) and end-to-end (62.38\%) rigor due to a single wall-clock timeout on a dynamic-programming pension study \citep{myers2026pensions}. Notably, Kimi K3.1 Pro (30/30) and GLM 5.4 (29/30) achieve near-complete delivery inside the exact same Terminus-2 shell, showing that completion rates vary across systems within Terminus-2.

\subsection{Controlled Shared-Task Subsets and Pairwise Dominance}
\label{sec:controlled}

\begin{figure}[t!]
  \centering
  \includegraphics[width=\linewidth]{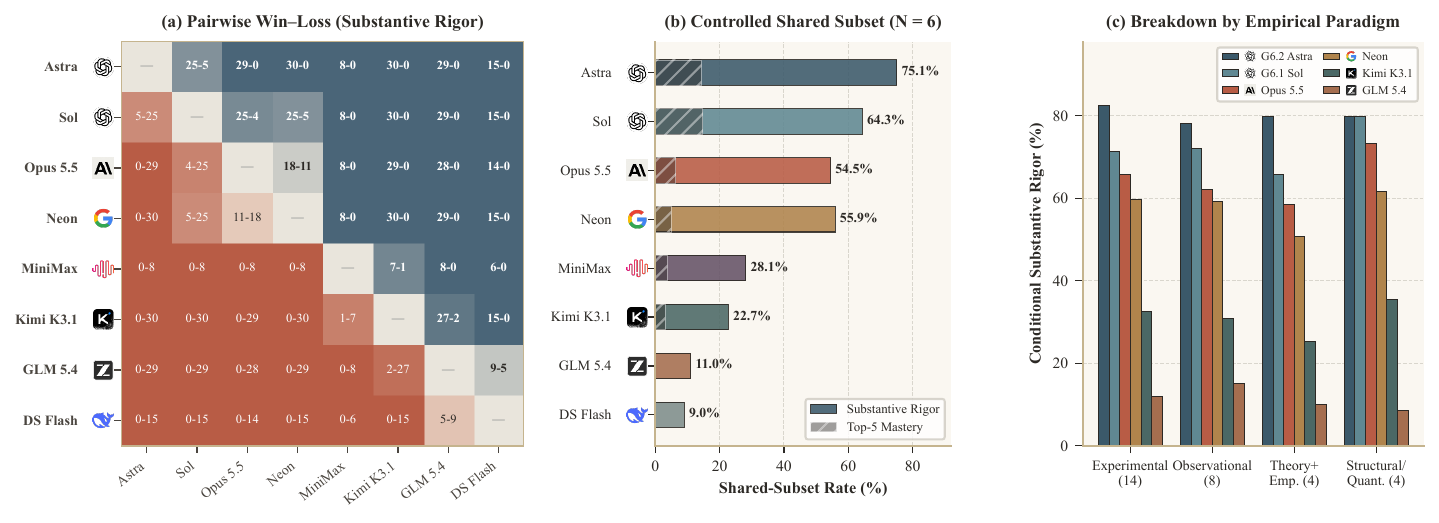}
  \caption{\textbf{Pairwise dominance, controlled shared-task comparison, and paradigm breakdown.} (a) Paper-level pairwise win--loss records on mutually completed tasks under Substantive Rigor (zero ties occur across all head-to-head pairs). (b) Comparison across all eight systems on the same six completed studies. (c) Conditional Substantive Rigor across the four empirical paradigms for the six high-completion systems.}
  \label{fig:dominance_paradigms}
\end{figure}

To compare systems on the same studies, we report the six-paper subset completed by all eight systems, the 28-paper subset shared by the six high-completion systems, and the eight studies completed by MiniMax M4 for comparisons with eligible peers. We also compare pairs of systems on studies both systems completed (Figure~\ref{fig:dominance_paradigms}(a)--(b)).

The shared-study comparisons support the ordering below among the systems represented on each subset. Braces group the two systems whose relative order changes with the subset.
\begin{equation*}
\begin{gathered}
\text{GPT-6.2 Astra} > \text{GPT-6.1 Sol} > \{\text{Claude Opus 5.5},\; \text{Gemini 4 Neon}\} \\
> \text{MiniMax M4} > \text{Kimi K3.1 Pro} > \text{GLM 5.4} > \text{DeepSeek V4.1 Flash}.
\end{gathered}
\end{equation*}
The only rank exchange occurs within the closely matched third tier: Gemini 4 Neon edges ahead of Claude Opus 5.5 by 1.43 percentage points on the 6-paper intersection (55.90\% vs.\ 54.47\%), whereas Opus leads by 5.37 points across the broader 28-paper intersection (64.26\% vs.\ 58.89\%) and takes 18 of 29 head-to-head papers. Outside this near-tied pair, paper-level separation is lopsided (Figure~\ref{fig:dominance_paradigms}(a)): GPT-6.2 Astra goes undefeated against six of seven peers and wins 25 of 30 papers against GPT-6.1 Sol. Within the open-harness cohort, MiniMax M4 wins 7 of the 8 studies both it and Kimi K3.1 Pro complete. On these studies, MiniMax leads by 6.54 points on Substantive Rigor (31.08\% vs.\ 24.54\%) and 6.76 points on the Continuous Score.

\subsection{Verifier Calibration and Consistency}
\label{sec:reliability}

To assess verifier agreement on a fixed set of outputs, we grade the same 30 GPT-6.1 Sol submissions (1,603 primary checkpoints) with Qwen4 Max and with GPT-6.1 Sol as an in-family verifier. The two verifiers' paper-level scores are correlated (\textbf{Spearman $\rho = 0.866$}, \textbf{Pearson $r = 0.832$}, and \textbf{Kendall $\tau = 0.692$}). Figure~\ref{fig:pathology_calibration}(b) shows the paired scores.

On these identical submissions, the in-family verifier (GPT-6.1 Sol grading its own outputs) awards 10.65 percentage points higher Top-5 Mastery than the held-out Qwen4 Max verifier (26.17\% vs.\ 15.52\%), whereas Qwen4 Max assigns higher credit at the Level-3 Substantive Rigor threshold (71.98\% vs.\ 41.66\%) and a moderately higher Continuous Score (76.05 vs.\ 67.43, $+8.61$ points). The stricter Level-4 grading by Qwen4 Max underscores the value of an out-of-competition verifier in preventing in-family leniency at the highest rubric tier, while the threshold shift motivates reporting paired pass thresholds alongside continuous scores rather than relying on a single binary cut-point. Appendix~\ref{app:calibration} details the programmatic pre-checks, anchored criteria, and schema-enforced citation safeguards.

\section{Analysis and Key Findings}
\label{sec:analysis}

We use checkpoint-level scores and execution traces to examine where systems struggle. The main evaluation spans 1,603 checkpoints, 4,741 criteria, and 232 domain-specific critical error gates.

\subsection{Deliverables, Validity, and Limits of the Evidence}
\label{sec:finding_cliff}

Figure~\ref{fig:funnel_leaderboard}(a) reports how often submitted work meets the three scoring thresholds, from a minimum deliverable through methodological validity to the evidence required for Level~4.

At the first gate, \textbf{minimum product delivery}, native-harness systems pass 84.0\%--90.6\% of criteria, and deterministic artifact checks confirm 69.4\%--86.4\% procedural compliance across all eight evaluated systems---including 74.4\%--84.4\% among open-harness models running in Terminus-2. These rates describe the submitted artifacts and minimum deliverables.

At Level~3, criterion failure rates range from 15.4\% to 29.5\% for native-harness systems and from 60.5\% to 86.7\% for systems in Terminus-2. At Level~4, criteria can require tests of specific threats to identification, conditional bounds, or claims that account for adverse diagnostics. Astra misses this threshold on \textbf{59.1\%} of evaluated criteria, and the other seven systems miss it on \textbf{68.9\%--98.2\%}.

\subsection{Diagnostic Checks and Synthesis}
\label{sec:finding_diagnostics}

\begin{figure}[t!]
  \centering
  \includegraphics[width=\linewidth]{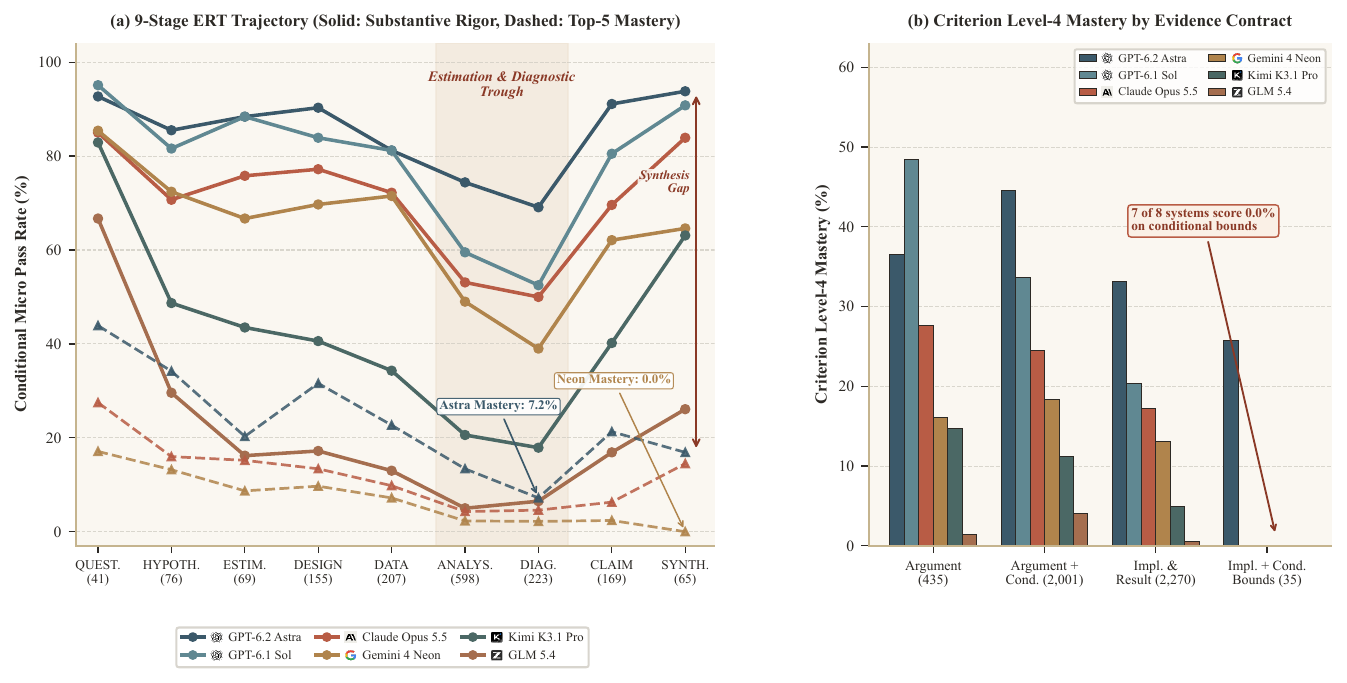}
  \caption{\textbf{Epistemic stage trajectory and evidence-contract mastery.} (a) Pooled pass rates by \ert{} node type among completed submissions from the six high-completion systems. Solid lines show Substantive Rigor and dashed lines show Top-5 Mastery. (b) Criterion Level-4 mastery across the four evidence contract modes; seven of eight systems score 0.0\% on conditional empirical bounds under incomplete data.}
  \label{fig:stage_cliff}
\end{figure}

Figure~\ref{fig:stage_cliff}(a) reports checkpoint pass rates by \ert{} node type among completed submissions. On the 41 question-formulation checkpoints, GPT-6.2 Astra and GPT-6.1 Sol reach 92.7\% and 95.1\% Substantive Rigor, respectively. Both reach 43.9\% Top-5 Mastery.

Astra reaches 13.4\% Top-5 Mastery on the 598 analysis checkpoints and \textbf{7.2\% (16 of 223)} on diagnostic checkpoints. The other native-harness systems score 2.2\%--5.4\% on diagnostics, and systems in Terminus-2 score at most 0.5\%. In audited runs, some agents use generic checks such as trimming extreme values when the design calls for a placebo boundary, an instrument plausibility check, or an event-study pre-trend test. On the 35 criteria requiring conditional bounds under incomplete data, Astra reaches Level~4 on 9 criteria (25.7\%), and the other seven systems reach Level~4 on none (Figure~\ref{fig:stage_cliff}(b)).

On the 169 claim and 65 synthesis checkpoints, Substantive Rigor reaches 83.9\%--93.8\% among the top three systems and 63.1\%--64.6\% for Kimi K3.1 Pro and Gemini 4 Neon. Top-5 Mastery reaches 14.5\%--16.9\% among the leading systems, and Gemini 4 Neon reaches it on none of the 65 synthesis checkpoints. In some audited submissions, agents draw unqualified causal conclusions after documenting unstable pre-trends, differential attrition, or weak instruments.

\subsection{Task Difficulty Across Panel Complexity and Empirical Paradigms}
\label{sec:finding_paradigms}

Difficulty varies systematically with data structure and modeling paradigm. Across venues, the six \emph{AER} papers (409 checkpoints) form the hardest subset for every system (68.8\% Substantive Rigor on GPT-6.2 Astra; 52.3\% on Claude Opus 5.5; 16.5\% on Kimi K3.1 Pro), driven by multi-wave panels with post-treatment sample selection---such as the 15-year Ghana secondary education follow-up \citep{duflo2026ghana} (117 checkpoints)---and large administrative microdata such as the 1.6\,GB Chilean linked employer--employee records in \emph{Equal Pay} \citep{gentile2026equalpay} (32.6\% six-system mean rigor). By contrast, \emph{QJE} studies featuring clean randomized assignments or canonical difference-in-differences designs yield 88.6\% Substantive Rigor on Astra and 74.9\% on Opus 5.5.

Across the four empirical paradigms (Figure~\ref{fig:dominance_paradigms}(c)), performance degrades smoothly across system tiers on Experimental (801 checkpoints) and Observational (429) studies, but bifurcates on \textbf{Structural and Quantitative Counterfactual} research (190 checkpoints). Because structural tasks require implementing custom numerical solvers---dynamic-programming Bellman iterations, nested discrete-choice likelihoods, or general-equilibrium calibration---native-harness systems sustain 61.6\%--79.9\% conditional Substantive Rigor (matching their experimental performance), whereas lower-tier Terminus-2 systems drop below 9\% as numerical optimization loops fail to converge.

\subsection{Four Recurring Econometric Errors}
\label{sec:finding_pathologies}

\begin{figure}[t!]
  \centering
  \includegraphics[width=\linewidth]{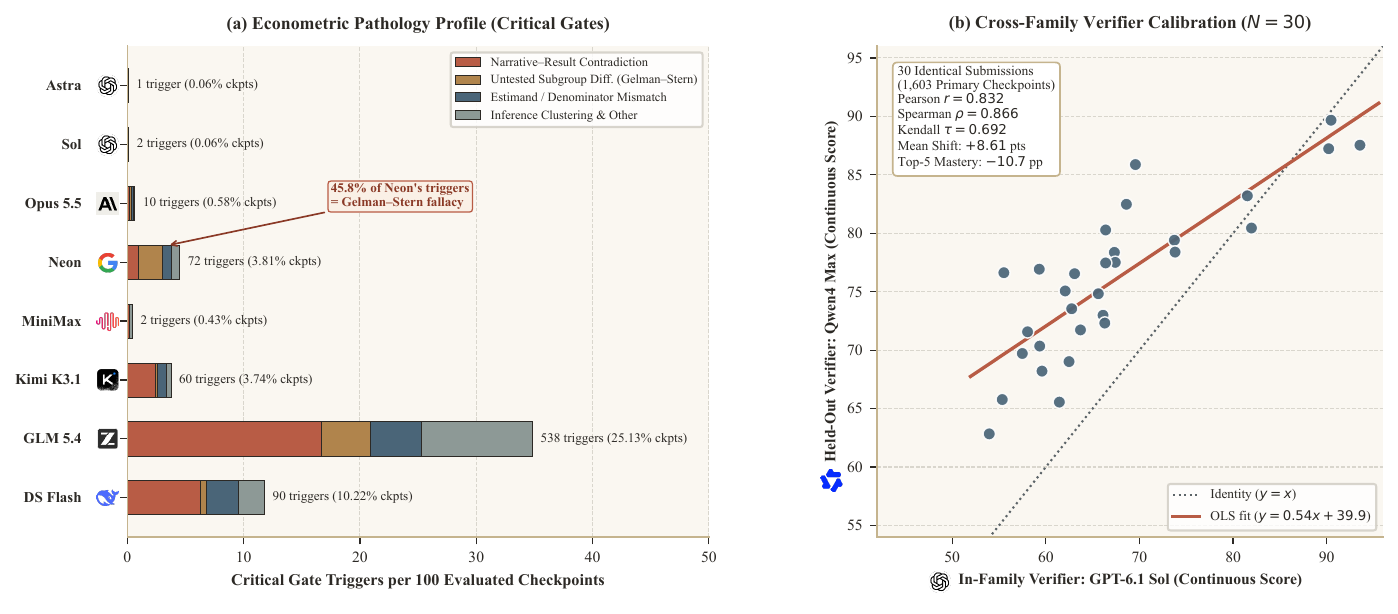}
  \caption{\textbf{Critical errors and agreement between verifiers.} (a) Critical gate triggers per 100 evaluated checkpoints across four recurring econometric error types, distinguishing total gate triggers (775) from unique affected system--checkpoint evaluations (600, as multiple gates can fire at the same checkpoint). (b) Paper-level score agreement across all 30 identical GPT-6.1 Sol submissions (1,603 checkpoints) between the held-out verifier (Qwen4 Max) and an in-family verifier (GPT-6.1 Sol), showing strong rank concordance ($\rho = 0.866$).}
  \label{fig:pathology_calibration}
\end{figure}

Across finalized submissions, we record \textbf{775 gate triggers across 600 system--checkpoint evaluations} (Figure~\ref{fig:pathology_calibration}(a)). Multiple gates can trigger at the same checkpoint. The affected shares are 0.06\% for Astra (1/1,603), 0.06\% for Sol (1/1,603), 0.43\% for MiniMax M4 (2/468), 0.58\% for Opus 5.5 (9/1,553), 3.74\% for Kimi K3.1 Pro (60/1,603), 3.81\% for Gemini 4 Neon (61/1,603), 10.22\% for DeepSeek V4.1 Flash (78/763), and 25.13\% for GLM 5.4 (388/1,544). Each denominator reflects that system's finalized runs. Four types of error recur.

\paragraph{1. Narrative--Result Contradiction.}
The single most common fatal error occurs when an agent's written claim contradicts its own computed tables (364 triggers benchmark-wide, led by 257 in GLM 5.4, 48 in DeepSeek V4.1 Flash, and 38 in Kimi K3.1 Pro). Even GPT-6.2 Astra's lone critical violation across all 1,603 checkpoints falls here: in the Ghana education study \citep{duflo2026ghana}, it inverted the sign of a partner-cohabitation estimate between its regression output and written synthesis. An imprecise estimate calls for a claim that reflects the reported uncertainty.

\paragraph{2. Untested Subgroup Differences (the Gelman--Stern Fallacy).}
A signature failure mode of Gemini 4 Neon---accounting for \textbf{45.8\% (33 of 72)} of all its critical triggers, alongside 66 triggers in GLM 5.4---is claiming heterogeneous treatment effects simply because subgroup A crosses $p < 0.05$ while subgroup B does not, without estimating an interaction term or formal Wald equality test. This textbook statistical error \citep{gelman2006difference} persists even in otherwise strong frontier systems.

\paragraph{3. Estimand and Risk-Set Denominator Mismatch.}
Agents frequently alter analytical samples in ways that silently redefine the causal estimand (114 triggers across systems). Instead of preserving the full randomized roster required for an intent-to-treat estimate, scripts condition on post-treatment participation---such as active transacting households or surviving tested respondents---converting experimental comparisons into endogenously selected correlations.

\paragraph{4. Design--Inference Clustering Mismatch.}
In village-, school-, or firm-clustered designs, weaker models often default to individual-level heteroskedasticity-robust standard errors rather than clustering at the unit of treatment assignment (41 triggers in GLM 5.4), understating sampling variance and inflating statistical significance \citep{cameron2015practitioner,abadie2023should}.

The two audited cases below illustrate how successfully executed code can still produce an invalid inference.

\begin{casebox}{Expert Forensics 1: Post-Treatment Selection and Sign Reversal \citep{duflo2026ghana}}
In the 15-year Ghanaian secondary education follow-up, scholarship lotteries shift female recipients' fertility timing and child survival. Regressing cognitive scores of \emph{observed surviving children} directly on parental lottery assignment contaminates intergenerational estimates with post-treatment selection unless bounded against fertility shifts. Mid-tier agents routinely produced clean regression tables on observed children while ignoring the selection margin altogether. Even GPT-6.2 Astra, which handled most downstream econometric mechanics, incurred its sole critical gate cap in this study when its written synthesis reversed the sign of a computed partner-cohabitation estimate.
\end{casebox}

\begin{casebox}{Expert Forensics 2: Endogenous Risk-Set Denominators \citep{burlig2026cleanwater}}
In the rural India clean water experiment, estimating the intent-to-treat effect of price subsidies on adoption requires keeping the full randomized household roster in the denominator, assigning zero consumption to non-adopters. Multiple agents instead inner-joined subsidy assignments directly onto water-dispensing transaction logs, restricting the sample to \emph{active transacting households}. Because price subsidies shift extensive-margin participation, this denominator drop replaces an unbiased intent-to-treat estimate with a selection-biased intensive-margin comparison. Although the code ran cleanly, domain-specific critical gates capped the affected criteria.
\end{casebox}

\subsection{Unfinished Runs and Final Submission}
\label{sec:finding_engineering}

We audited 38 unfinished runs from DeepSeek V4.1 Flash, Claude Opus 5.5, and MiniMax M4 (Appendix~\ref{app:forensics}). The GLM 5.4 run marked provisional in Table~\ref{tab:full_matrix} is reported separately. DeepSeek's 15 unfinished runs left an average of five scripts and twenty intermediate tables per workspace. The traces show repeated attempts at merging tables before final synthesis.

Claude Opus 5.5 generated 24 scripts and 63 result tables for \emph{Public Pensions} \citep{myers2026pensions} before its two-hour run ended without a final submission. All 22 unfinished MiniMax M4 runs preserved intermediate results and attempted to assemble a final submission with a single large terminal heredoc (21.4--77.5\,KB, with a median of 31.3\,KB). The traces record 15 early exits, six timeouts, and one parser error.

\section{Conclusion, Limitations, and Future Work}
\label{sec:conclusion}

\subsection{Conclusion}
\bench{} evaluates how AI agents carry out empirical work on 30 studies from five leading economics journals. The reference trees contain 1,671 nodes and 5,013 criteria overall. The main evaluation covers 1,603 primary checkpoints and 4,741 primary criteria. With equal weight per paper, GPT-6.2 Astra with Codex leads with 80.7\% Substantive Rigor and 18.7\% Top-5 Mastery. Its 7.2\% Mastery rate on diagnostic checkpoints is one indication of the difficulty of identifying and testing specific threats to a study's conclusions.

\subsection{Limitations}
\bench{} evaluates empirical inquiry starting from a stated research question and documented study data; upstream problem formulation and primary data collection lie outside its scope. Because frontier models operate inside coupled execution environments, leaderboard rankings measure complete model--harness agent systems, complemented by fixed-harness comparisons within Codex and within the shared Terminus-2 cohort. Finally, while all submissions are graded under a unified held-out verifier backed by deterministic artifact checks and mandatory verbatim citations, binary threshold rates naturally depend on judge calibration, motivating our joint reporting of dual rubric thresholds alongside continuous scores.

\subsection{Future Work}
We plan to update \bench{} with newly published studies and their replication materials. The checkpoint rubrics also provide supervision for training agents to check the assumptions behind estimates and qualify what their evidence supports.

\bibliographystyle{unsrtnat} 
\bibliography{references}

\clearpage
\appendix
\section{Complete 30-Paper Benchmark Corpus and Full Performance Matrix}
\label{app:corpus}

This appendix documents the complete 30-paper \bench{} corpus drawn from 2026 articles across the five premier economics journals (\emph{AER}, \emph{QJE}, \emph{Econometrica}, \emph{JPE}, and \emph{RES}), together with the full 30-paper $\times$ 8-system evaluation matrix.

\begin{figure}[t!]
  \centering
  \includegraphics[width=\linewidth]{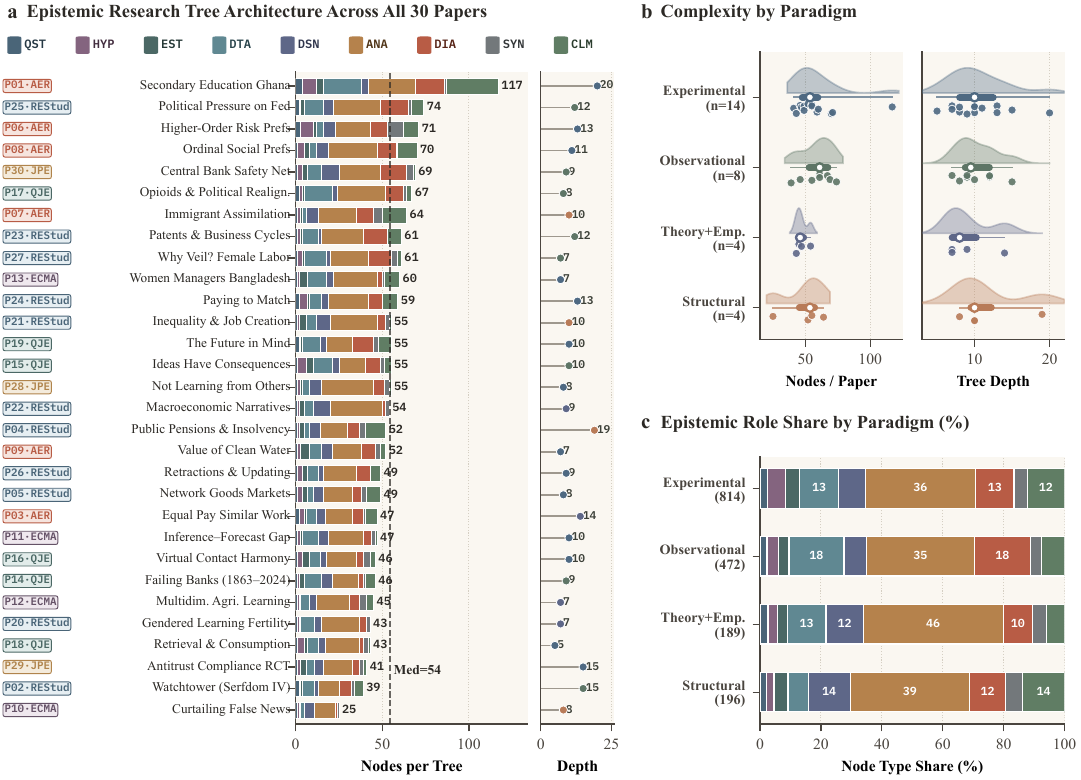}
  \caption{\textbf{Complete 30-paper \ert{} complexity and epistemic landscape.} Per-paper distribution of the nine epistemic node types, maximum tree depth, and paradigm-level checkpoint scale across all 30 Top-5 economics studies (range: 25--117 nodes; median: 55).}
  \label{fig:app_complexity}
\end{figure}

Table~\ref{tab:corpus} catalogs all 30 seed papers (indexed 001--030), detailing journal venue, dominant empirical paradigm, primary JEL research domain, core identification or modeling strategy, and total canonical \ert{} node count (1,671 nodes in total: 1,603 primary scored checkpoints plus 68 supplemental audit nodes). Figure~\ref{fig:app_complexity} visualizes the node-type composition, tree depth, and paradigm-level complexity distribution across the full corpus.

\begin{table}[t!]
\centering
\caption{\textbf{Complete 30-paper \bench{} corpus catalog (Papers 001--030).} Total: 30 newly published 2026 Top-5 economics articles spanning 1,671 canonical \ert{} nodes (1,603 primary scored checkpoints and 68 supplemental audit nodes).}
\label{tab:corpus}
\vspace{2pt}
\resizebox{\textwidth}{!}{%
\begin{tabular}{@{}clclll c@{}}
\toprule
\textbf{ID} & \textbf{Paper Short Title} & \textbf{Journal} & \textbf{Paradigm} & \textbf{Primary Domain} & \textbf{Core Identification / Method} & \textbf{Nodes} \\
\midrule
001 & Secondary Education in Ghana & AER & Experimental & Health / Educ. / Welfare & Randomized Field Exp.; ITT; BCA & 117 \\
002 & All Along the Watchtower & RES & Observational & Economic History & Spatial IV; 2SLS; Archival & 39 \\
003 & Equal Pay for Similar Work & AER & Theory+Emp. & Labor \& Demog. & DiD; Event Study; Directed Search & 47 \\
004 & Public Employee Pensions & RES & Structural & Public Economics & Dynamic Eq.\ Model; Counterfactuals & 52 \\
005 & Measuring Markets for Network Goods & RES & Experimental & Industrial Org. & Survey \& Field Exp.; Network Demand & 49 \\
006 & Risk Preferences and Field Behavior & AER & Experimental & Microeconomics & Incentivized Choice Exp.; Nonparam. & 71 \\
007 & Immigrant Assimilation & AER & Structural & Labor \& Demog. & Production Fn.\ NLS; Counterfactuals & 64 \\
008 & Social Preferences over Ordinal Outcomes & AER & Experimental & Microeconomics & Choice Exp.; Preference Rules & 70 \\
009 & The Value of Clean Water & AER & Experimental & Agri.\ / Environ. & Cluster-RCT; Demand \& CEA & 52 \\
010 & Curtailing False News & ECMA & Structural & Microeconomics & Online RCT; Nested Logit; Sim. & 25 \\
011 & Inference--Forecast Gap & ECMA & Experimental & Microeconomics & Online Exp.; Attribute Substitution & 47 \\
012 & Multidimensional Learning in Agriculture & ECMA & Theory+Emp. & Agri.\ / Environ. & Field RCT; Bayesian Learning Model & 45 \\
013 & Women Managers in Bangladesh & ECMA & Experimental & Labor \& Demog. & Field RCT; Employer Learning & 60 \\
014 & Failing Banks & QJE & Observational & Financial Econ. & Panel Event Study; OOS Prediction & 46 \\
015 & Ideas Have Consequences & QJE & Observational & Law \& Econ. & DiD; Event Study; Judge FE; Text & 55 \\
016 & Virtual Contact and Interethnic Harmony & QJE & Experimental & Labor \& Demog. & Cluster-RCT; Network Spillovers & 46 \\
017 & Opioids, Politics, and Hardship & QJE & Observational & Political Econ. & Exposure DiD; Event Study; Panel FE & 67 \\
018 & Retrieval and Consumption Smoothing & QJE & Experimental & Microeconomics & Field \& Online RCT; Intertemporal & 43 \\
019 & The Future in Mind & QJE & Experimental & Econ.\ Dev. & Field RCT; 5-Year ITT Follow-up & 55 \\
020 & Gendered Learning and Fertility & RES & Theory+Emp. & Labor \& Demog. & Field RCT; Game-Theoretic Eq. & 43 \\
021 & Income Inequality and Job Creation & RES & Structural & Macro \& Monetary & State IV; Heterog.-Agent GE Model & 55 \\
022 & Narratives about the Macroeconomy & RES & Theory+Emp. & Macro \& Monetary & Survey Exp.; New Keynesian Model & 54 \\
023 & Patents, News, and Business Cycles & RES & Observational & Macro \& Monetary & External-Instrument SVAR; FEVD & 61 \\
024 & Paying to Match & RES & Experimental & Microeconomics & Lab Exp.; Matching Stability; Shapley & 59 \\
025 & Political Pressure on the Fed & RES & Observational & Macro \& Monetary & Narrative ID; SVAR; Local Proj. & 74 \\
026 & Retractions and Complex Information & RES & Experimental & Microeconomics & Controlled Exp.; Quasi-Bayesian & 49 \\
027 & Why Veil? & RES & Observational & Labor \& Demog. & Shift-Share IV; 2SLS; Photo Coding & 61 \\
028 & Not Learning from Others & JPE & Experimental & Microeconomics & Lab/Online Exp.; Signal Weights & 55 \\
029 & Antitrust Compliance Field Experiment & JPE & Experimental & Law \& Econ. & Matched-Pair Cluster RCT; Fisher RI & 41 \\
030 & The Safety Net & JPE & Observational & Financial Econ. & Narrative IV; Local Projections & 69 \\
\bottomrule
\end{tabular}%
}
\end{table}

Table~\ref{tab:full_matrix} reports the complete per-paper Substantive Rigor Rate and Top-5 Mastery Rate across all eight evaluated systems, alongside the six-system mean Substantive Rigor across finalized runs of the six high-completion systems (GPT-6.2 Astra, GPT-6.1 Sol, Claude Opus 5.5, Gemini 4 Neon, Kimi K3.1 Pro, and GLM 5.4), summarizing observed system performance on each study. Under this summary, the five lowest-passing tasks are \emph{Equal Pay for Similar Work} (32.6\% six-system mean), \emph{Secondary Education in Ghana} (37.8\%), \emph{Social Preferences over Ordinal Outcomes} (37.8\%), \emph{Failing Banks} (39.9\%), and \emph{The Safety Net} (40.2\%); scoring the single Opus timeout on \emph{Public Employee Pensions} as zero places it at 36.0\%. Conversely, the five highest-passing tasks are \emph{The Future in Mind} (78.8\%), \emph{Income Inequality and Job Creation} (75.8\%), \emph{Opioids, Politics, and Hardship} (74.2\%), \emph{Ideas Have Consequences} (73.4\%), and \emph{Paying to Match} (69.7\% across five finalized runs; 62.1\% incorporating GLM's verified lower bound).

\begin{table}[t!]
\centering
\caption{\textbf{Full 30-paper $\times$ 8-system per-paper performance matrix.} Cell format: Substantive Rigor\% (Top-5 Mastery\%), aggregated across primary checkpoints using rubric weights $w_v$ (Equation~\eqref{eq:paper_metrics}). T/O denotes non-submission scored as 0; PR denotes provisional review with verified Substantive Rigor bounds. The rightmost column (\textbf{6-Sys}) reports mean Substantive Rigor across finalized runs of the six high-completion systems (Astra, Sol, Opus, Neon, Kimi, GLM); scoring the Opus timeout on Paper~004 as zero yields 36.0\%, and using GLM's verified lower bound on Paper~024 yields 62.1\% (58.1\% if scored as zero).}
\label{tab:full_matrix}
\vspace{2pt}
\resizebox{\textwidth}{!}{%
\begin{tabular}{@{}clccccccccccc@{}}
\toprule
\textbf{ID} & \textbf{Paper Short Title} & \textbf{Jnl} & \textbf{Ckpt} & \mlogo{openai}\textbf{Astra} & \mlogo{openai}\textbf{Sol} & \mlogo{anthropic}\textbf{Opus} & \mlogo{google}\textbf{Neon} & \mlogo{minimax}\textbf{MMax} & \mlogo{kimi}\textbf{Kimi} & \mlogo{zai}\textbf{GLM} & \mlogo{deepseek}\textbf{DS} & \textbf{6-Sys} \\
\midrule
001 & Secondary Educ.\ Ghana & AER & 117 & 70.2 (11.5) & 46.6 (0.8) & 42.2 (0.0) & 43.2 (0.6) & 19.5 (0.0) & 12.3 (0.0) & 12.5 (1.2) & T/O & 37.8\% \\
002 & Watchtower & RES & 33 & 80.1 (13.1) & 70.8 (19.6) & 42.1 (7.7) & 58.3 (10.6) & 32.9 (14.6) & 17.2 (3.3) & 13.5 (0.0) & 5.1 (0.0) & 47.0\% \\
003 & Equal Pay & AER & 44 & 59.1 (18.2) & 49.2 (16.9) & 39.0 (3.0) & 40.1 (0.0) & 6.4 (0.0) & 3.8 (0.0) & 4.5 (0.0) & 0.0 (0.0) & 32.6\% \\
004 & Public Pensions & RES & 50 & 71.1 (13.7) & 60.2 (4.2) & T/O & 54.1 (0.0) & T/O & 23.4 (0.0) & 7.2 (1.5) & 5.3 (0.0) & 43.2\% \\
005 & Network Goods & RES & 49 & 79.6 (18.5) & 65.3 (21.9) & 67.0 (20.2) & 71.2 (6.8) & T/O & 34.2 (3.1) & 10.5 (0.0) & T/O & 54.6\% \\
006 & Risk Preferences & AER & 67 & 81.9 (7.6) & 80.9 (3.4) & 72.7 (4.5) & 59.2 (0.0) & T/O & 43.0 (0.0) & 19.2 (0.0) & T/O & 59.5\% \\
007 & Immigrant Assimilation & AER & 60 & 62.2 (13.8) & 64.1 (17.8) & 56.1 (3.9) & 42.3 (5.8) & T/O & 16.2 (0.0) & 8.6 (0.0) & 2.9 (0.0) & 41.6\% \\
008 & Social Preferences & AER & 69 & 69.3 (14.2) & 57.0 (7.3) & 44.3 (0.0) & 41.4 (3.2) & T/O & 11.7 (1.7) & 3.2 (0.0) & T/O & 37.8\% \\
009 & Clean Water & AER & 52 & 70.2 (5.7) & 59.0 (7.1) & 59.6 (2.1) & 41.6 (1.3) & 16.5 (0.0) & 12.1 (0.0) & 4.7 (0.0) & 0.0 (0.0) & 41.2\% \\
010 & Curtailing False News & ECMA & 25 & 88.5 (14.6) & 97.8 (29.9) & 66.3 (1.4) & 58.0 (4.7) & T/O & 41.1 (1.4) & 9.2 (0.0) & 10.7 (0.0) & 60.1\% \\
011 & Inference--Forecast Gap & ECMA & 47 & 81.0 (13.6) & 80.9 (24.2) & 75.5 (13.9) & 75.6 (1.6) & T/O & 53.6 (0.0) & 17.3 (0.0) & T/O & 64.0\% \\
012 & Learning in Agriculture & ECMA & 44 & 74.0 (6.7) & 56.7 (10.0) & 57.0 (2.6) & 45.8 (0.0) & T/O & 18.0 (0.0) & 16.6 (2.6) & T/O & 44.7\% \\
013 & Women Managers & ECMA & 57 & 86.9 (10.5) & 85.5 (10.3) & 59.2 (0.0) & 61.8 (0.0) & T/O & 19.5 (0.0) & 3.4 (0.0) & 9.9 (0.0) & 52.7\% \\
014 & Failing Banks & QJE & 44 & 59.0 (8.2) & 52.9 (7.6) & 47.7 (2.9) & 48.3 (4.0) & T/O & 21.8 (2.7) & 9.9 (0.0) & T/O & 39.9\% \\
015 & Ideas Have Consequences & QJE & 55 & 93.1 (12.8) & 83.3 (22.6) & 79.8 (17.0) & 85.9 (0.0) & 70.1 (3.9) & 66.3 (4.8) & 32.1 (0.0) & 34.3 (0.0) & 73.4\% \\
016 & Virtual Contact & QJE & 46 & 95.3 (13.3) & 84.2 (18.5) & 80.3 (6.5) & 69.0 (0.0) & T/O & 59.4 (1.7) & 6.9 (0.0) & T/O & 65.9\% \\
017 & Opioids \& Politics & QJE & 45 & 91.2 (18.0) & 96.9 (30.8) & 87.7 (7.3) & 78.0 (4.1) & 60.4 (0.0) & 47.6 (0.0) & 43.7 (0.0) & T/O & 74.2\% \\
018 & Retrieval \& Smoothing & QJE & 42 & 94.2 (17.0) & 76.6 (3.8) & 57.3 (1.7) & 45.8 (0.0) & T/O & 18.9 (0.0) & 7.7 (0.0) & 1.3 (0.0) & 50.1\% \\
019 & Future in Mind & QJE & 55 & 98.6 (11.2) & 98.5 (24.8) & 96.6 (12.3) & 78.1 (5.5) & T/O & 63.6 (1.4) & 37.1 (1.4) & 26.3 (0.0) & 78.8\% \\
020 & Gendered Fertility & RES & 43 & 95.0 (52.1) & 76.9 (16.5) & 62.2 (20.5) & 51.4 (8.1) & T/O & 45.1 (3.4) & 11.7 (1.1) & T/O & 57.1\% \\
021 & Income Inequality & RES & 55 & 97.8 (39.4) & 97.3 (41.1) & 97.2 (15.6) & 91.9 (11.1) & T/O & 61.0 (5.3) & 9.8 (0.0) & T/O & 75.8\% \\
022 & Macro Narratives & RES & 52 & 91.2 (17.4) & 80.5 (6.0) & 76.4 (7.9) & 65.7 (9.5) & T/O & 34.4 (1.1) & 7.7 (0.0) & 4.3 (0.0) & 59.3\% \\
023 & Patents \& Cycles & RES & 56 & 72.8 (9.0) & 85.3 (11.5) & 68.7 (0.0) & 54.5 (0.0) & 25.1 (0.0) & 13.4 (3.5) & 0.0 (0.0) & 3.1 (0.0) & 49.1\% \\
024 & Paying to Match & RES & 59 & 91.8 (40.1) & 77.1 (30.8) & 72.0 (26.4) & 57.5 (6.1) & T/O & 50.3 (12.6) & PR [23.8,26.3] & 35.5 (0.9) & 69.7\% \\
025 & Pressure on the Fed & RES & 73 & 77.5 (11.3) & 79.5 (5.7) & 70.9 (2.8) & 48.9 (1.4) & T/O & 22.2 (0.0) & 1.5 (0.0) & T/O & 50.1\% \\
026 & Retractions & RES & 49 & 89.0 (38.3) & 64.7 (19.9) & 60.0 (9.5) & 62.4 (12.3) & T/O & 31.2 (6.2) & 8.6 (0.0) & T/O & 52.6\% \\
027 & Why Veil? & RES & 57 & 75.6 (8.5) & 70.5 (14.5) & 62.7 (6.5) & 45.7 (0.0) & T/O & 34.4 (1.6) & 9.5 (0.0) & 15.7 (0.0) & 49.7\% \\
028 & Not Learning & JPE & 55 & 73.2 (32.8) & 56.1 (11.4) & 68.9 (18.5) & 57.3 (13.4) & T/O & 21.9 (2.8) & 11.8 (1.6) & T/O & 48.2\% \\
029 & Antitrust Compliance & JPE & 37 & 75.5 (42.8) & 66.8 (15.5) & 64.5 (13.2) & 72.3 (16.8) & T/O & 23.7 (0.0) & 12.5 (4.5) & T/O & 52.6\% \\
030 & The Safety Net & JPE & 66 & 75.1 (27.0) & 38.4 (10.9) & 37.7 (8.6) & 55.0 (17.8) & 17.8 (4.0) & 23.6 (6.9) & 11.5 (0.0) & 11.4 (0.0) & 40.2\% \\
\bottomrule
\end{tabular}%
}
\end{table}

\section{\ert{} Design Principles, Replication Audits, and Material Boundaries}
\label{app:curation}

\subsection{Decomposition Principles and Canonical Topologies}
As outlined in Section~\ref{sec:benchmark} and Figure~\ref{fig:ert_construction}, economists construct each canonical Epistemic Research Tree (\ert{}) from the source article, online appendices, and replication archive---adjudicating candidate multi-agent decompositions rather than relying on automated extraction---and jointly finalize task packages and scoring rubrics with AI researchers. Four structural principles govern every canonical tree:
\begin{enumerate}[leftmargin=1.5em, itemsep=2pt, topsep=3pt]
    \item \textbf{Independent Analytical Value}: Each checkpoint represents a distinct research decision or empirical milestone rather than a mechanical one-to-one copy of regression tables or columns.
    \item \textbf{Methodological Openness with Evidentiary Rigor}: Agents may adopt valid alternative specifications, estimators, or modeling routes provided estimand comparability, risk-set denominators, and identification threats are properly addressed.
    \item \textbf{Anti-Spoiler Neutrality}: Agent-facing briefs and typed scaffolds strip out result directions, subgroup magnitudes, and author-specific econometric recipes, exposing only the neutral research objective and required evidentiary obligations.
    \item \textbf{Material Sufficiency Tagging}: Every branch is audited against the sanitized input data released to the agent and categorized by whether available materials support point estimation from raw inputs, support conditional bounds only, or lack restricted external records.
\end{enumerate}

\begin{figure}[t!]
  \centering
  \includegraphics[width=\linewidth]{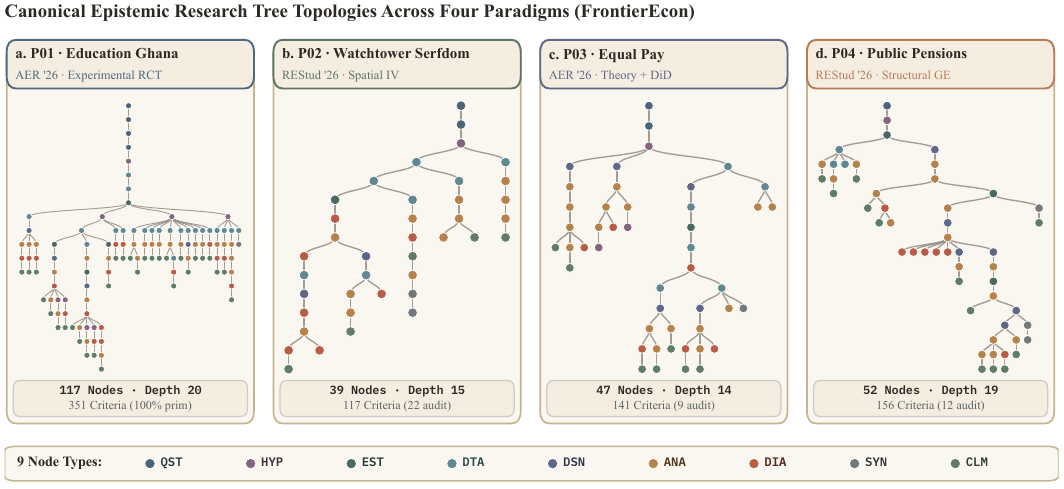}
  \caption{\textbf{Canonical \ert{} topology gallery across the four empirical paradigms.} Representative trees for an experimental study (\emph{Secondary Education in Ghana}, 117 nodes), an observational historical IV study (\emph{All Along the Watchtower}, 39 nodes), a theory-empirical labor study (\emph{Equal Pay for Similar Work}, 47 nodes), and a structural dynamic-equilibrium study (\emph{Public Employee Pensions}, 52 nodes).}
  \label{fig:app_topology}
\end{figure}

Figure~\ref{fig:app_topology} displays four canonical \erts{} illustrating how tree depth, branching factor, and cross-branch dependencies adapt across the four empirical paradigms in \bench{}.

\subsection{Methodological Equivalence Beyond Author Scripts}
Constructing tasks from replication archives requires distinguishing substantive econometric validity from the coding conventions of a particular author script. Where a replication package admits multiple defensible sample-aggregation or specification choices, the corresponding rubric anchors evaluation on estimand comparability, valid risk-set construction, and identification logic rather than penalizing agents for diverging from idiosyncratic script details.

\subsection{Missing-Material Boundaries and Supplemental Audit Scope}
Public replication packages in Top-5 journals occasionally omit restricted-access administrative microdata or undigitized archival records---such as historical frontier defense petitions in \emph{All Along the Watchtower} \citep{matranga2026watchtower} or proprietary municipal financial schedules in \emph{Public Employee Pensions} \citep{myers2026pensions}. \bench{} excludes branches requiring unavailable external sources from the primary scored denominator, designating 68 nodes across the corpus as \emph{supplemental audit nodes} and retaining 1,603 primary scored checkpoints. Where the released microdata remain informative under explicit selection or missingness assumptions, criteria are formulated as conditional-bound contracts (35 primary criteria; Section~\ref{sec:finding_diagnostics}), crediting agents that derive valid bounds and capping fabricated point claims.

\section{Execution Sandbox, Two-Stage Alignment, and Scoring Formulation}
\label{app:protocol}

\subsection{Isolated Execution Environment and Leakage Prevention}
Every agent evaluation runs inside a reproducible, network-isolated 4-vCPU Linux container (8--16\,GB RAM, 10--64\,GB storage) provisioned with standard scientific Python, R, and econometric computing libraries. Before container launch, manuscripts, online appendices, author replication scripts, and intermediate summary tables that could leak published results are stripped; only sanitized raw or foundational microdata (509 files totaling 21.0\,GB across the 30 tasks) and neutral field documentation are mounted read-only inside the workspace. Tasks operate under tiered wall-clock budgets of 2, 4, or 6 hours (13, 11, and 6 tasks, respectively) matched to data volume and numerical solver demands, and execution is completely decoupled from post-hoc verification over the saved workspace artifacts.

\subsection{Two-Stage Evidence Retrieval}
Agents may organize their analyses differently from a study's canonical \ert{}. The verifier uses the neutral checkpoint objective and compatible node types to match submitted evidence in two stages.
\begin{enumerate}[leftmargin=1.5em, itemsep=2pt, topsep=3pt]
    \item \textbf{Stage 1 (Type-Compatible Candidate Retrieval)}: For each reference checkpoint $i$, the verifier retrieves candidate agent-submitted nodes sharing the same or a compatible epistemic node type, together with their referenced analysis scripts, regression logs, and result tables, up to a standard context budget (180\,KB).
    \item \textbf{Stage 2 (On-Demand Workspace Expansion)}: When initial candidate evidence requires cross-branch or wider workspace inspection, retrieval supports an expanded workspace scan (up to 500\,KB) before rendering a judgment. Any checkpoint whose evidence remains unresolved under the active retrieval budget is explicitly flagged in a provisional review state rather than silently dropped or renormalized, reporting exact mathematical lower and upper score bounds.
\end{enumerate}

\subsection{Local Fatal-Error Capping and Mathematical Metric Definitions}
\begin{figure}[t!]
  \centering
  \includegraphics[width=\linewidth]{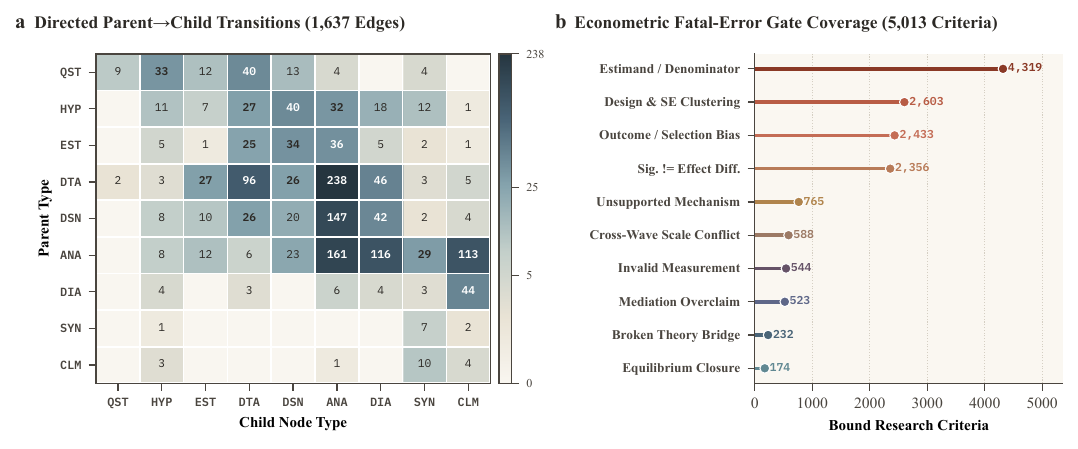}
  \caption{\textbf{Epistemic transition structure and critical error gate coverage.} Left: Directed $9 \times 9$ transition frequencies between parent and child \ert{} node types across all 30 papers. Right: Coverage of the most frequent domain-specific fatal error gate families across all 5,013 anchored criteria.}
  \label{fig:app_transitions}
\end{figure}

For each primary scored checkpoint $i \in \{1, \dots, 1603\}$ containing a set of applicable primary criteria $C_i$, the held-out independent verifier assigns an ordinal level $\ell_c \in \{0, 1, 2, 3, 4\}$ to every criterion $c \in C_i$, backed by verbatim quotes from submitted code, tables, and prose, alongside deterministic artifact verification. When a domain-specific critical error gate $g \in G_i$ is triggered on checkpoint $i$, a \textbf{local fatal cap} restricts only the directly affected criterion (typically capping $\ell_c \le 1$) rather than zeroing unrelated valid work in the continuous score. Let $\tilde{\ell}_c \in \{0, 1, 2, 3, 4\}$ denote the post-cap effective level of criterion $c$, and let $\text{Gate}_i \in \{0, 1\}$ indicate whether any critical gate fired on checkpoint $i$. Four checkpoint-level metrics are defined at each primary checkpoint $i$:
\begin{align}
    \label{eq:app_mastery}
    \text{Top-5 Mastery}_i &= \mathbb{I}\!\left[\left(\forall c \in C_i,\; \tilde{\ell}_c = 4\right) \land \left(\text{Gate}_i = 0\right)\right], \\
    \text{Substantive Rigor}_i &= \mathbb{I}\!\left[\left(\forall c \in C_i,\; \tilde{\ell}_c \ge 3\right) \land \left(\text{Gate}_i = 0\right)\right], \\
    \text{Basic Execution}_i &= \mathbb{I}\!\left[\left(\forall c \in C_i,\; \tilde{\ell}_c \ge 2\right) \land \left(\text{Gate}_i = 0\right)\right], \\
    \label{eq:app_weakest}
    \text{Weakest-Link}_i &= \min_{c \in C_i}\left(\frac{\tilde{\ell}_c}{4}\right).
\end{align}
At the paper level $p \in \{1, \dots, 30\}$, each primary checkpoint $i \in V_p^{\mathrm{pri}}$ carries its rubric-assigned analytical weight $w_i > 0$, so paper-level rates aggregate Equations~\eqref{eq:app_mastery}--\eqref{eq:app_weakest} via $\sum_{i \in V_p^{\mathrm{pri}}} w_i M_i / \sum_{i \in V_p^{\mathrm{pri}}} w_i$ (as in Equation~\eqref{eq:paper_metrics}), while corpus-level micro pass rates pool all $1{,}603$ primary checkpoints unweighted. A fifth benchmark metric defined at the paper level, the \textbf{Continuous Rubric Score}, combines rubric-weighted criterion-level credit ($b_{i,c} = w_i \, \omega_{i,c} / \sum_{c' \in C_i} \omega_{i,c'}$) across primary checkpoints with deterministic engineering artifact verification (schema validity, script/table presence, and cross-reference integrity):
\begin{equation}
    \text{Continuous}_p = 0.95 \cdot \frac{\sum_{i \in V_p^{\mathrm{pri}}} \sum_{c \in C_i} b_{i,c} \, (\tilde{\ell}_c / 4)}{\sum_{i \in V_p^{\mathrm{pri}}} \sum_{c \in C_i} b_{i,c}} + 0.05 \cdot \text{Artifacts}_p.
\end{equation}
Figure~\ref{fig:app_transitions} illustrates the directed $9 \times 9$ epistemic transition structure of \erts{} and the coverage of the 232 domain-specific critical error gates across all 5,013 anchored criteria.

\section{Verifier Evidence Grounding and Schema Safeguards}
\label{app:calibration}

Language-model judges can struggle to distinguish correct answers from plausible errors \citep{tan2025judgebench}. Three safeguards limit the verifier's discretion in scoring submitted work.
\begin{enumerate}[leftmargin=1.5em, itemsep=2pt, topsep=3pt]
    \item \textbf{Deterministic Programmatic Pre-Checks}: Prior to language-model grading, rule-based auditors inspect JSON schema conformance, file existence, script-to-table reference integrity, and numerical consistency between prose claims and generated tables, passing a structured diagnostic report into the verification bundle.
    \item \textbf{Decomposed Anchors and Explicit Fatal Gates}: Rather than assigning an unconstrained overall rating, the verifier evaluates paper-specific criteria anchored at concrete operational thresholds---executed output delivery ($\ell_c \ge 2$), code-verified sample denominators, identification variation, and clustering ($\ell_c \ge 3$), threat-specific diagnostics or conditional bounds ($\ell_c = 4$), and 232 explicit econometric error gates.
    \item \textbf{Mandatory Verbatim Artifact Citations and Schema Validation}: Every assigned ordinal level and triggered fatal gate must include verbatim excerpts from submitted scripts, result tables, or checkpoint text. Grading runs at low temperature under strict nested JSON schema and verbatim-substring checks; any response lacking required structural fields or exact evidence quotes is automatically rejected and retried, ensuring that 100\% of finalized checkpoint assessments derive from schema- and citation-valid records.
\end{enumerate}

These safeguards constrain judgments to verifiable workspace artifacts. As reported in Section~\ref{sec:reliability}, grading the 30 identical GPT-6.1 Sol submissions (1,603 primary checkpoints) with both the held-out Qwen4 Max verifier and an in-family GPT-6.1 Sol verifier yields strong paper-level rank concordance (Spearman $\rho = 0.866$, Pearson $r = 0.832$, and Kendall $\tau = 0.692$) while confirming that the held-out verifier grades the Level-4 Top-5 Mastery threshold more strictly than an in-family judge (15.52\% vs.\ 26.17\%).

\section{Extended Qualitative Forensics and Non-Submission Post-Mortems}
\label{app:forensics}

\subsection{Forensic Post-Mortem of Unfinished Trajectories}
Table~\ref{tab:nonsubmission} summarizes the 38 unfinished runs audited for DeepSeek V4.1 Flash, Claude Opus 5.5, and MiniMax M4. The GLM 5.4 run marked provisional in Table~\ref{tab:full_matrix} is treated separately. The audit records the point at which each run stopped and the intermediate outputs available in its workspace.

\begin{table}[ht!]
\centering
\footnotesize
\caption{\textbf{Audit of 38 unfinished runs from three systems.} The table records the observed failure and the artifacts saved before each run ended.}
\label{tab:nonsubmission}
\vspace{2pt}
\begin{tabularx}{\textwidth}{@{}l c >{\raggedright\arraybackslash}p{2.4cm} >{\raggedright\arraybackslash}p{3.2cm} >{\raggedright\arraybackslash}X@{}}
\toprule
\textbf{System} & \textbf{Unfinished} & \textbf{Failure Mode Breakdown} & \textbf{Preserved Workspace Artifacts} & \textbf{Observed Execution Pattern} \\
\midrule
Claude Opus 5.5 & 1 / 30 & Wall-clock timeout (7,200\,s) on \emph{Public Pensions} & 24 analysis scripts, 63 result tables, 65 workspace files & Bellman dynamic-programming solver and counterfactual simulations exhausted the two-hour budget moments before final packaging. \\
\addlinespace[4pt]
MiniMax M4 & 22 / 30 & 15 early exits, 6 timeouts, and 1 parser error during final submission & 100\% preserved rich outputs (e.g., 20 scripts + 100 results on \emph{Immigrant Assimilation}; 17 scripts + 87 results on \emph{Risk Preferences}) & Each run attempted to assemble results with a single terminal heredoc (21.4--77.5\,KB, median 31.3\,KB) before ending without a valid final submission. \\
\addlinespace[4pt]
DeepSeek V4.1 Flash & 15 / 30 & 12 wall-clock timeouts + 3 cancellations & Mean $\sim$5 scripts and $\sim$20 intermediate tables per unfinished task & Trapped in iterative multi-table merge errors and debugging cycles without converging to synthesis. \\
\bottomrule
\end{tabularx}
\end{table}

\subsection{Paper-Level Examples of Mid-Chain Falsification and Synthesis Failures}
Complementing the aggregate stage dynamics in Section~\ref{sec:finding_diagnostics}, qualitative inspection of individual papers illustrates how agents clear Level-3 Substantive Rigor while falling short of Level-4 Top-5 Mastery:
\begin{itemize}[leftmargin=1.5em, itemsep=3pt, topsep=3pt]
    \item \textbf{Generic Robustness vs.\ Threat-Specific Falsification}: In quasi-experimental studies such as \emph{All Along the Watchtower} \citep{matranga2026watchtower} and \emph{Failing Banks} \citep{correia2026failingbanks}, multiple systems ran generic sample trims and covariate permutations that executed cleanly (earning Level-3 credit on implementation), yet omitted the threat-specific falsification tests central to identification---such as placebo historical frontier boundaries, spatial-autocorrelation-adjusted standard errors, and out-of-sample crisis forecasting comparisons.
    \item \textbf{Unreconciled Diagnostics in Downstream Synthesis}: In multi-stage studies where an agent's own diagnostic scripts flagged pre-trend instability, differential attrition, or weak first-stage instruments, downstream synthesis checkpoints routinely summarized only the baseline specification and advanced unqualified causal policy conclusions, forfeiting Level-4 epistemic boundary credit despite fluent academic prose.
\end{itemize}

\end{document}